%% file: main.tex
\pdfoutput=1
\documentclass[10pt,twocolumn,letterpaper]{article}

\usepackage[pagenumbers]{cvpr}   %

\input{preamble}

\input{numbers}   %

\definecolor{cvprblue}{rgb}{0.21,0.49,0.74}
\usepackage[pagebackref,breaklinks,colorlinks,allcolors=cvprblue]{hyperref}

\def\confName{CVPR}
\def\confYear{2027}

\title{LiveSeed: Attention Entropy Knows Which Seeds to Keep}

\author{Alex J. McDermott$^{1,2}$\quad Silpa Vadakkeeveetil Sreelatha$^{2}$\quad Anjan Dutta$^{2}$\quad Yi-Zhe Song$^{1,2}$\\
$^{1}$SketchX\quad $^{2}$People-Centred AI, University of Surrey\\
{\small\tt \{alex.mcdermott, s.vadakkeeveetilsreelatha, anjan.dutta, y.song\}@surrey.ac.uk}\\[0.3em]
{\small Code and data: \url{https://github.com/alex-mcdermott/LiveSeed}}}   %

\begin{document}
\maketitle
\input{sec/0_abstract}
\input{fig/teaser}   %
\input{sec/1_intro}
\input{sec/2_related}
\input{sec/3_method}

\input{sec/4_experiments}
\input{sec/5_conclusion}
\input{sec/6_llmstatement}   %
{
    \small
    \bibliographystyle{ieeenat_fullname}
    \bibliography{main}
}

\input{sec/X_suppl}

\end{document}

%% file: preamble.tex
\usepackage{cuted}            %
\usepackage{caption}
\usepackage{tikz}
\usetikzlibrary{arrows.meta,positioning,calc}
\usepackage{algorithm}
\usepackage{algpseudocode}
\usepackage{multirow}
\usepackage{makecell}
\usepackage{xspace}
\usepackage{microtype}
\usepackage{pifont}
\usepackage{enumitem}
\usepackage{placeins}      %

\newcommand{\method}{LiveSeed\xspace}

\newcommand{\myparagraph}[1]{\vspace{2pt}\noindent{\bf #1:}}

\newcommand{\Nbar}{\bar{N}}

\definecolor{tbdred}{rgb}{0.80,0.05,0.05}

\newcommand{\expid}[1]{\texorpdfstring{\textcolor{tbdred}{\,{\footnotesize[#1]}}}{}}
\definecolor{songblue}{HTML}{0B7398}

\newcommand{\notdone}[1]{{\color{tbdred}#1}}

\renewcommand{\notdone}[1]{}
\renewcommand{\expid}[1]{}   %

\renewcommand{\paragraph}[1]{\vspace{2pt}\noindent\textbf{#1}}

%% file: numbers.tex
\newcommand{\ResAbssChance}{10\%\xspace}
\newcommand{\ResAbssCodeUpdated}{+0.0037 [+0.0020, +0.0054]\xspace}
\newcommand{\ResAbssCombAbove}{5\xspace}
\newcommand{\ResAbssCombRange}{2--37\%\xspace}
\newcommand{\ResAbssFiveRange}{1--36\%\xspace}
\newcommand{\ResAbssOnlyRange}{$-$5--30\%\xspace}
\newcommand{\ResAbssPools}{12\xspace}
\newcommand{\ResAbssRhoRange}{$-$0.01 to +0.33\xspace}

\newcommand{\ResAbssTopRange}{8--22\%\xspace}

\newcommand{\ResCatAttribute}{0.39\xspace}
\newcommand{\ResCatCounting}{0.03\xspace}

\newcommand{\ResCatLocation}{0.33\xspace}
\newcommand{\ResCatNonSpatial}{0.46\xspace}

\newcommand{\ResCostAbssOverhead}{+47--69\%\xspace}
\newcommand{\ResCostBestOfTenX}{10--14$\times$\xspace}
\newcommand{\ResCostExitFiveBetter}{7\xspace}

\newcommand{\ResCostExitFiveN}{12\xspace}
\newcommand{\ResCostFastExitFiveX}{0.69--0.84$\times$\xspace}
\newcommand{\ResCostFastOverheadThree}{+10--14\%\xspace}

\newcommand{\ResCostMaxExitFiveX}{0.74--0.97$\times$\xspace}
\newcommand{\ResCostMaxOverheadThree}{+16--26\%\xspace}
\newcommand{\ResCostMaxTableOneX}{0.96--1.37$\times$\xspace}
\newcommand{\ResCostTopOneX}{1.4--2.2$\times$\xspace}

\newcommand{\ResEFifteenCompositeBetter}{2\xspace}

\newcommand{\ResEFourClip}{9\xspace}
\newcommand{\ResEFourClipN}{18\xspace}
\newcommand{\ResEFourFastHeld}{34\xspace}

\newcommand{\ResEFourHPS}{18\xspace}
\newcommand{\ResEFourHPSN}{18\xspace}
\newcommand{\ResEFourHeld}{41\xspace}
\newcommand{\ResEFourHeldN}{54\xspace}
\newcommand{\ResEFourteenBokSig}{84\xspace}
\newcommand{\ResEFourteenCells}{120\xspace}
\newcommand{\ResEFourteenLsSig}{12\xspace}
\newcommand{\ResEThirteenBokAhead}{10\xspace}
\newcommand{\ResEThirteenN}{10\xspace}

\newcommand{\ResEarlyFLUXSix}{40\%\xspace}
\newcommand{\ResEarlyFLUXThree}{27\%\xspace}

\newcommand{\ResFluxHeldoutPrevRange}{4--32\%\xspace}
\newcommand{\ResFluxPrevHPSTwo}{8\%\xspace}
\newcommand{\ResFluxPrevIRTwo}{4\%\xspace}
\newcommand{\ResHtHEq}{112\xspace}
\newcommand{\ResHtHEqHeld}{77\xspace}
\newcommand{\ResHtHEqHeldN}{108\xspace}
\newcommand{\ResHtHEqN}{144\xspace}
\newcommand{\ResHtHList}{ABSS 60/72; NPNet 20/24; Golden 59/72; CoRe$^2$ 19/24; Probe-Select 9/12; InitNO 5/12; AE 4/12; ND 2/12\xspace}
\newcommand{\ResHumanAlphaAlign}{0.31\xspace}
\newcommand{\ResHumanAlphaQuality}{0.22\xspace}
\newcommand{\ResHumanICCAlign}{0.55\xspace}
\newcommand{\ResHumanICCQuality}{0.42\xspace}
\newcommand{\ResHumanImages}{4{,}800\xspace}
\newcommand{\ResHumanMedianMinutes}{14.0\xspace}

\newcommand{\ResHumanPay}{\pounds2.40\xspace}
\newcommand{\ResHumanPooledFirstPick}{12.4\%\xspace}
\newcommand{\ResHumanPooledPrefTen}{+0.12 [+0.03, +0.21]\xspace}
\newcommand{\ResHumanPromptsPerModel}{120\xspace}
\newcommand{\ResHumanRaters}{360\xspace}
\newcommand{\ResHumanRatings}{28{,}800\xspace}
\newcommand{\ResHumanRepeatAlign}{0.75\xspace}
\newcommand{\ResHumanRepeatAlignCeiling}{0.75\xspace}
\newcommand{\ResHumanRepeatQuality}{0.35\xspace}
\newcommand{\ResHumanRepeatQualityCeiling}{0.66\xspace}

\newcommand{\ResHumanTopThree}{1{,}440\xspace}

\newcommand{\ResJudgeAbssMean}{0.51\xspace}

\newcommand{\ResJudgeOracleMean}{0.95\xspace}

\newcommand{\ResJudgePostMean}{0.63\xspace}

\newcommand{\ResJudgePrevMean}{0.56\xspace}
\newcommand{\ResJudgePrevPools}{nine\xspace}

\newcommand{\ResJudgePrevSig}{five\xspace}

\newcommand{\ResJudgeRidgeJudgeMean}{0.50\xspace}

\newcommand{\ResJudgeRidgeMean}{0.51\xspace}

\newcommand{\ResLiveFusedFive}{1.92\xspace}
\newcommand{\ResLiveFusedNbar}{1.96\xspace}
\newcommand{\ResLiveFusedRidge}{2.16\xspace}

\newcommand{\ResLiveUnfusedRidge}{5.35\xspace}

\newcommand{\ResPredBestEvalQualitySDM}{0.23\xspace}

\newcommand{\ResPredMaxIQSDM}{0.41\xspace}
\newcommand{\ResPredMaxIQSDXL}{0.46\xspace}

\newcommand{\ResPredRhoQualitySDM}{0.38\xspace}
\newcommand{\ResPredRhoQualitySDXL}{0.40\xspace}

\newcommand{\ResProbePools}{three\xspace}
\newcommand{\ResProbeRhoRange}{$-$0.10 to +0.05\xspace}
\newcommand{\ResQualAbssBoth}{437\xspace}
\newcommand{\ResQualDiffer}{1633\xspace}
\newcommand{\ResQualLiveSeedBoth}{638\xspace}
\newcommand{\ResQualPrompts}{1956\xspace}
\newcommand{\ResQwenBestTwoPick}{+3.43$^{*}$ (21\%, $\Nbar\!=\!2.00$)\xspace}

\newcommand{\ResQwenRidgeThree}{+4.25$^{*}$ (23\%, $\Nbar\!=\!1.54$)\xspace}
\newcommand{\ResQwenRidgeTwelve}{+5.50$^{*}$ (31\%, $\Nbar\!=\!3.16$)\xspace}
\newcommand{\ResRecallMin}{0.97\xspace}
\newcommand{\ResRunsAbssBelow}{twelve\xspace}

\newcommand{\ResRunsAbssN}{thirteen\xspace}
\newcommand{\ResRunsFiveRange}{13--41\%\xspace}
\newcommand{\ResRunsN}{thirteen\xspace}
\newcommand{\ResRunsOneRange}{11--32\%\xspace}

\newcommand{\ResRunsRidgeRange}{17--47\%\xspace}
\newcommand{\ResTOneAbss}{60\xspace}
\newcommand{\ResTOneAbssHeld}{42\xspace}
\newcommand{\ResTOneAll}{39\xspace}
\newcommand{\ResTOneAllHeld}{23\xspace}
\newcommand{\ResTOneCells}{72\xspace}
\newcommand{\ResTOneEq}{49\xspace}
\newcommand{\ResTOneEqHeld}{32\xspace}
\newcommand{\ResTOneHeldCells}{54\xspace}

\newcommand{\ResTOneSigAbss}{24\xspace}
\newcommand{\ResTOneSigAbssHeld}{8\xspace}

\newcommand{\ResTOneUnetAbss}{20\xspace}
\newcommand{\ResTOneUnetAbssHeld}{14\xspace}
\newcommand{\ResTOneUnetAll}{5\xspace}
\newcommand{\ResTOneUnetAllHeld}{1\xspace}
\newcommand{\ResTOneUnetCells}{24\xspace}
\newcommand{\ResTOneUnetEq}{13\xspace}
\newcommand{\ResTOneUnetEqHeld}{8\xspace}
\newcommand{\ResTOneUnetHeldCells}{18\xspace}
\newcommand{\ResTOneUnetLostHeld}{17\xspace}
\newcommand{\ResTOneUnetLostToOptimisers}{16\xspace}

\newcommand{\ResTurboBestThreePick}{+7.86$^{*}$ (34\%, $\Nbar\!=\!3.00$)\xspace}
\newcommand{\ResTurboPSP}{+12.05$^{*}$ (50\%, $\Nbar\!=\!4.75$)\xspace}
\newcommand{\ResTurboPrevIROne}{+8.14$^{*}$ (31\%, $\Nbar\!=\!3.25$)\xspace}
\newcommand{\ResTurboPrompts}{200\xspace}
\newcommand{\ResTurboRidge}{+7.27$^{*}$ (30\%, $\Nbar\!=\!3.25$)\xspace}

\newcommand{\ResTwoExitNbarFifty}{9.9\xspace}

\newcommand{\ResTwoExitNbarTwenty}{4.4\xspace}
\newcommand{\ResTwoExitPctFifty}{23--36\%\xspace}

\newcommand{\ResTwoExitPctTwenty}{23--34\%\xspace}

\newcommand{\ResVendiMax}{2.9\%\xspace}

%% file: sec/0_abstract.tex
\begin{abstract}
Picking the best of several seeds is the simplest way to spend more compute on a text-to-image diffusion model, but also wasteful: every candidate is completed, then judged by an evaluator. Early-pruning methods still need a judge: a reward model on decoded previews, a trained probe, or subject tokens extracted by a language model. We show that the generator already carries its own quality signal. The entropy of its self-attention (U-Nets, Hunyuan-DiT) or joint attention (MMDiTs), read during the first denoising steps, predicts how people will rate the finished image. On 800 expert-rated images, it correlates with image quality at Spearman 0.40 and 0.38 (SDXL, SD3.5-Medium), above seven tested post-hoc evaluators ($\le$0.23), without decoding, auxiliary networks, or prompt annotation. \method turns this reading into a live selector: the $N$ seeds of a prompt run as one batch, are scored at one or two early exits, and only the survivors are completed. Two findings shape the design: seed ranking requires within-prompt calibration rather than cross-prompt rating prediction, and the signal reflects emerging layout coherence rather than object presence. Under ABSS's protocol, with competing methods rerun on identical seeds across six backbones, \method-Max outperforms ABSS in \ResTOneAbssHeld\ of \ResTOneHeldCells\ held-out comparisons and is never significantly worse. Selecting one of ten seeds costs \ResCostTopOneX\ the time of one image, versus \ResCostBestOfTenX\ for completing and scoring all ten. A crowd study of \ResHumanRatings\ ratings and 3,003 expert-ranked prompts further supports improved human preference.
\end{abstract}

%% file: fig/teaser.tex
\begin{figure}[t]
\centering
\includegraphics[width=\columnwidth]{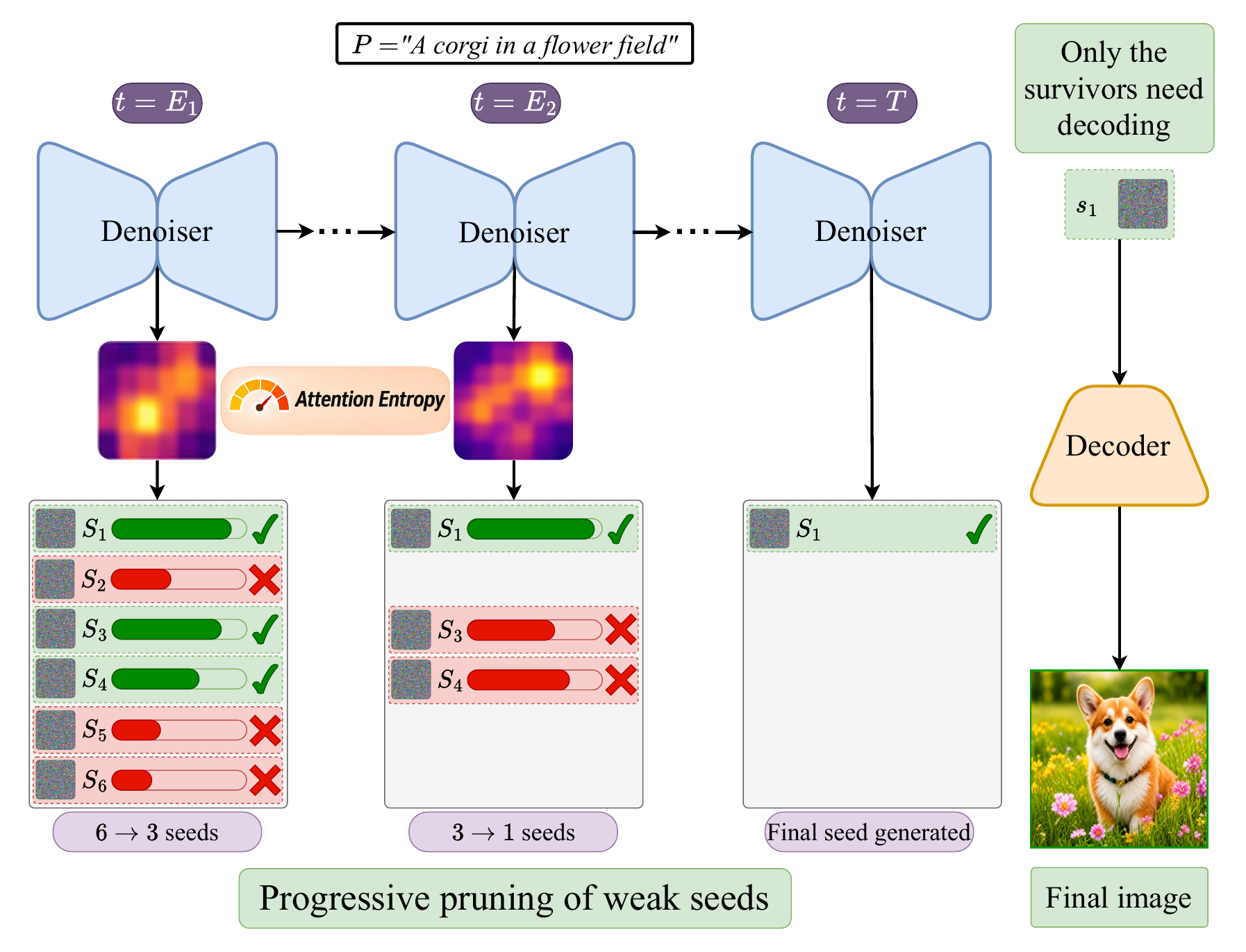}
\vspace{-20pt}
\caption{\textbf{\method overview.} Candidate seeds are denoised jointly and ranked using early attention entropy. Weaker seeds are pruned at early exits, while only the survivors are completed and decoded, avoiding intermediate decoding and auxiliary evaluators.}
\label{fig:teaser}
\vspace{-20pt}
\end{figure}

%% file: sec/1_intro.tex
\section{Introduction}
\label{sec:intro}

A text-to-image diffusion model answers a prompt by generating an image from an initial noise seed, whose choice can dramatically influence the result: objects may disappear, subjects may merge, or attributes may be assigned incorrectly~\cite{xu2025goodseed,li2025reliableseeds,ban2025crystal}. Practical pipelines therefore sample several seeds and keep the best, one of the simplest forms of inference-time scaling~\cite{karthik2023tryagain,ma2025inference,singhal2025general,uehara2025tutorial}. Conventional best-of-$N$ selection pays twice: once to finish all candidates and once to judge them using preference models~\cite{wu2023hpsv2,xu2023imagereward,kirstain2023pickapic} or vision-language evaluators~\cite{hu2023tifa,lin2024vqascore}. Pruning candidates early reduces the first cost but still relies on decoded previews or noisy latents scored by reward models~\cite{guimaraes2026psp,yu2025ttsnap}, trained quality probes~\cite{cui2026diffusionprobe,guo2026probeselect}, or, as in ABSS~\cite{zhang2026abss}, cross-attention read after the first 20\% of denoising on core subject tokens that a language model identified. However, early decoded previews are often uninformative, particularly for flow transformers, while subject-based attention may indicate whether objects are present but not whether they are arranged coherently. This raises a fundamental question: \emph{Can promising seeds be identified directly from the generator's internal representations before the images are completed?}

We ask whether the generator already knows. The layout of an image emerges in the first denoising steps~\cite{hertz2023prompt,tumanyan2023plug,balaji2022ediffi,zhang2024tgate}, and is negotiated through attention: U-Net self-attention captures interactions between image regions, while joint attention in multimodal diffusion transformers (MMDiTs) mixes image and text tokens~\cite{esser2024sd3,cai2025ditctrl,helbling2025conceptattention}. We read one scalar per attention block and step, the Shannon entropy of its attention rows averaged over heads and queries, through existing attention processors without additional denoiser passes, decoding or auxiliary networks. The intuition is that attention organisation reveals whether a seed is developing a coherent scene rather than merely generating its constituent objects. Indeed, using 800 expert-rated images, this reading predicts human image-quality ratings at Spearman \ResPredRhoQualitySDXL\ on SDXL~\cite{podell2023sdxl} and \ResPredRhoQualitySDM\ on SD3.5-Medium~\cite{esser2024sd3} within the first three of thirty steps. This is already above all seven post-hoc evaluators ($\rho\leq\ResPredBestEvalQualitySDM$), and reading twelve steps raises it to \ResPredMaxIQSDXL\ and \ResPredMaxIQSDM. On SDXL, it also predicts prompt alignment comparably to preference models (\cref{sec:predict}).

\method turns this reading into a selector that operates during generation (\cref{fig:teaser}). The $N$ seeds of a prompt are denoised as one batch, while attention hooks record entropy readings $E_{b,t}$ for each seed, block $b$ and step $t$. At an early exit, these readings are standardised across the active seed batch and combined into a calibrated score: \method-Fast uses a signed mean of at most five block--step readings, whereas \method-Max uses a ridge-weighted sum of all available readings. Only the highest-scoring seeds continue, with one or two exits progressively pruning the remaining candidates. The readings, signs and weights are calibrated offline on seed pools scored by an evaluator (HPSv2.1~\cite{wu2023hpsv2} by default) or by humans, maximising within-prompt selection gain (\cref{sec:calib}); results use held-out prompts, metrics and human ratings. Thus, \method requires no auxiliary evaluator or denoiser training at inference, and the selected image remains unchanged from what the generator would have produced using that seed.

Two findings shape this design. First, predicting image quality and ranking seeds require different calibrations. Most preference-score variance lies between prompts, so a reading fitted across prompts largely captures prompt difficulty rather than differences between seeds. Indeed, readings that best predict human ratings yield negligible or negative selection gains, whereas calibration within seed pools consistently improves selection (\cref{sec:calib}). Second, the signal is primarily structural: it reflects whether the emerging layout is coherent, with intact anatomy, consistent spatial relationships and correctly bound attributes, rather than merely whether named objects are present. This is supported by human evaluations and stronger correlations on relational and attribute prompts, while gains remain limited on the fine-grained GenEval~2 benchmark~\cite{kamath2025geneval2} (\cref{sec:humans,sec:scope}). %

We evaluate \method against existing seed selectors and noise optimisers under ABSS's protocol, using the same prompts and seeds across six diffusion backbones (\cref{sec:select}); against best-of-$N$ at comparable computational budgets (\cref{sec:cost}); and against human judgements through a crowd study of \ResHumanRatings\ ratings and an expert-ranked benchmark of 3,003 prompts (\cref{sec:humans}). %
Across six backbones, \method-Max outperforms ABSS in \ResTOneAbssHeld\ of \ResTOneHeldCells\ held-out comparisons and is never significantly worse, while \method-Fast requires only \ResCostFastExitFiveX\ of ABSS's inference time at step 5. Moreover, \method identifies promising seeds even when early decoded previews are uninformative, generalises across prompt sets without recalibration, and improves human preference. These findings demonstrate effective and computationally efficient seed selection without auxiliary evaluation at inference.

Our main contributions are fourfold: \ding{182} We introduce an intrinsic attention-entropy reading that predicts human image-quality judgements from the earliest denoising steps, without decoding, prompt annotation or auxiliary networks (\cref{sec:predict}). \ding{183} We propose \method, an efficient early-exit seed selector for U-Net and DiT generators, demonstrating consistent improvements over existing seed-selection methods and gains in human preference (\cref{sec:select,sec:humans}). \ding{184} We establish the distinction between predicting quality across prompts and ranking seeds within a prompt, motivating a dedicated within-prompt calibration strategy (\cref{sec:calib}). \ding{185} We investigate what early attention entropy captures, showing its sensitivity to emerging structural and relational coherence while identifying its limitations in fine-grained compositional accuracy (\cref{sec:scope}).

%% file: sec/2_related.tex
\section{Related Work}
\label{sec:related}

\myparagraph{Seed Selection and Noise Optimisation}
Existing methods improve text-to-image generation by selecting or optimising initial noise seeds. Seed-selection methods identify favourable seeds offline~\cite{xu2025goodseed,li2025reliableseeds} or use attention-based criteria, as in ABSS~\cite{zhang2026abss}. Optimisation methods instead change the sample: by gradient steps on an attention objective, on the latents during denoising~\cite{chefer2023attend} or on the initial noise~\cite{guo2024initno}, by optimising the noise against a reward~\cite{eyring2024reno,kasaei2025carinox,miao2025noisediffusion}, or with a trained noise network~\cite{zhou2025goldennoise}, at the cost of additional computation or training. Unlike these methods, \method selects among unmodified seeds using early attention entropy alone: with no evaluator, language model or trained network at inference, and the kept image is the one the generator would have produced.

\begin{figure*}[!t]
\centering
\includegraphics[width=\textwidth]{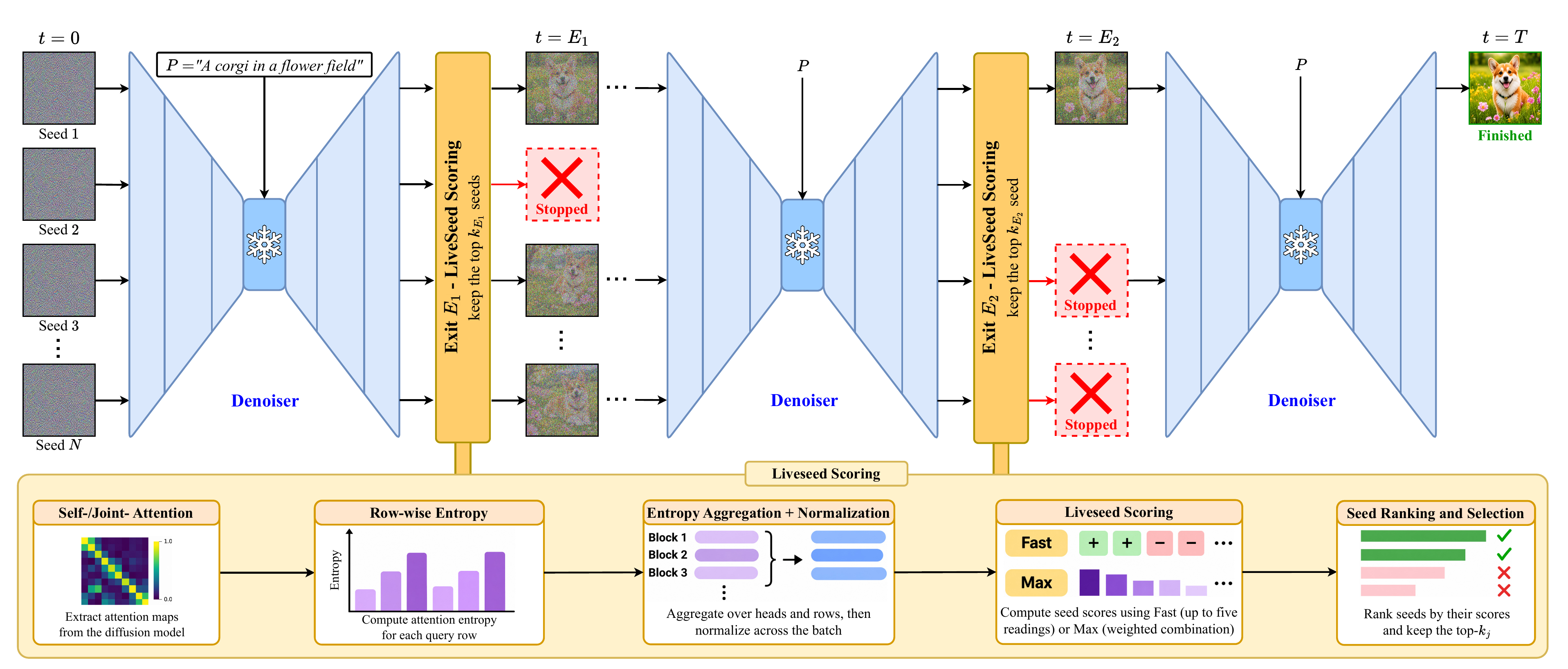}
\vspace{-20pt}
\caption{\textbf{How \method decides.} Attention hooks extract block-wise entropy for each seed during denoising (\cref{eq:entropy}). The readings are standardised across seeds and combined using calibrated \method-Fast signs or \method-Max ridge weights (gold; \cref{eq:score,eq:score_max}). At each exit, only the top-$k$ seeds continue, while the rest are pruned. Scoring is calibrated offline using evaluator or human ratings (\cref{sec:calib}).}
\vspace{-20pt}
\label{fig:method}
\end{figure*}

\myparagraph{Early Quality Assessment and Inference-Time Scaling}
Image quality is commonly assessed using preference models~\cite{wu2023hpsv2,ma2025hpsv3,xu2023imagereward,kirstain2023pickapic}, image--text similarity~\cite{hessel2021clipscore}, VQA-based evaluators~\cite{hu2023tifa,lin2024vqascore}, or diffusion-based scores~\cite{hong2024cas,yu2025lift}. Compositional benchmarks reveal limitations in fine-grained alignment~\cite{huang2025t2icompbench,li2024genaibench,ghosh2023geneval,kamath2025geneval2}, while metric-specific optimisation risks reward gaming~\cite{skalse2022reward,ma2025inference}. Inference-time scaling improves generation through evaluation-based selection~\cite{ma2025inference,singhal2025general,zhang2025classicalsearch,jain2025dts}, but incurs substantial computational costs. Early-pruning methods reduce these costs using decoded previews~\cite{guimaraes2026psp}, noise-aware reward models~\cite{yu2025ttsnap}, or trained probes and latent verifiers~\cite{cui2026diffusionprobe,guo2026probeselect,bucciarelli2026vhs,liu2026dinalrm,lyu2026drm}; verifier-free approaches also exploit intrinsic energies~\cite{he2025vfscale}. In contrast, \method enables early seed selection directly from attention entropy, without decoding, auxiliary evaluators, or additional network training at inference.

\myparagraph{Attention as an Intrinsic Quality Signal}
The layout of an image is decided early and in attention: injecting early attention maps fixes the composition~\cite{hertz2023prompt,tumanyan2023plug}, the text is consulted mostly at high noise levels~\cite{balaji2022ediffi,zhang2024tgate}, and object placement is already latent in the initial noise~\cite{ban2025crystal,mao2024lottery}. In multimodal diffusion transformers, joint attention captures image--text interactions and layer-specific semantic information~\cite{cai2025ditctrl,kim2025seg4diff,helbling2025conceptattention,wei2025freeflux}. Attention entropy has been explored for memorisation~\cite{ren2024memorization} and guidance~\cite{berrada2025erg} in diffusion models, and for predicting answer correctness in language models~\cite{ostmeier2026headentropy}. Closest to our work, Diffusion Probe~\cite{cui2026diffusionprobe} trains a quality predictor on early cross-attention statistics, ANSE~\cite{kim2026anse} ranks video diffusion noises by attention-entropy disagreement under stochastic masks, and ABSS~\cite{zhang2026abss} selects seeds by cross-attention to language-model-identified subject tokens. Unlike these, \method extracts deterministic self- or joint-attention entropy during denoising, trains no network, needs nothing from the prompt, and is calibrated for within-prompt seed ranking.

%% file: sec/3_method.tex
\section{Method}
\label{sec:method}

\myparagraph{Problem Formulation}
A latent diffusion model~\cite{rombach2022ldm,esser2024sd3} denoises a Gaussian latent $z_T$ over $T$ steps using a prompt-conditioned U-Net or diffusion transformer. Given a prompt $P$ and $N$ candidate seeds $\mathcal{X}=\{x_i\}_{i=1}^{N}$, let $z_T^{(i)}\sim\mathcal{N}(0,I)$ denote the initial latent of seed $x_i$ and $I_i=\mathcal{G}_{\theta}(P,z_T^{(i)})$ its generated image. For a fixed model and sampler, the seed determines the output. Given a quality function $y(I_i,P)$, the ideal objective is to select the $k$ highest-quality seeds:
\begin{equation}
\mathcal{X}^{*} =
\underset{\substack{\mathcal{S}\subseteq\mathcal{X}\\|\mathcal{S}|=k}}
{\arg\max}
\frac{1}{k}\sum_{x_i\in\mathcal{S}}y(I_i,P).
\label{eq:problem}
\end{equation}

Conventional best-of-$N$ selection requires generating and evaluating all candidates. Instead, \method~(\cref{fig:method}) operates across four stages to reduce computation without intermediate decoding or modifying generation trajectories. First, we extract attention-entropy readings from the denoiser's early steps (\cref{sec:reading}). Second, we combine these readings into seed scores using either a sparse or weighted formulation (\cref{sec:forms}). Third, we calibrate the scoring functions offline on pools of seeds to optimise within-prompt ranking (\cref{sec:calib}). Finally, we progressively prune lower-ranked candidates at exit steps $s<T$, completing only the survivors (\cref{sec:live}). We further justify our choice of self- and joint-attention over cross-attention in \cref{sec:why_sa}.

\subsection{The Reading: Attention Entropy}
\label{sec:reading}

\myparagraph{Attention-row Entropy}
Image quality depends not only on object presence but also on the spatial organisation established during denoising. Since attention mediates interactions between image regions, we investigate its entropy as an early seed-quality signal. For seed $x$ at step $t$, attention block $b$ computes, per head $h$ of $H$ (head dimension $d$), 
$A_{b,t,h}(x)=\operatorname{softmax}(Q_{b,t,h}K_{b,t,h}^{\top}/\sqrt{d})\in\mathbb{R}^{S\times K}$,
where row $A_{b,t,h,i}(x)$ distributes spatial query $i$ over $K$ keys. In the self-attention of a U-Net or of Hunyuan-DiT~\cite{li2024hunyuandit}, $K=S$ spatial tokens; in MMDiT joint attention~\cite{esser2024sd3,flux2024}, keys include image and text tokens, while only image-query rows are considered. Unlike cross-attention, neither requires identifying prompt subjects (\cref{sec:why_sa}). We measure attention concentration through normalised Shannon entropy:
\begin{equation}
\begin{aligned}
\eta_{b,t,h,i}(x)
&= -\frac{1}{\ln K}
\sum_{j=1}^{K} A_{b,t,h,i,j}(x)
\ln A_{b,t,h,i,j}(x),\\
E_{b,t}(x)
&= \frac{1}{HS}
\sum_{h=1}^{H}\sum_{i=1}^{S}
\eta_{b,t,h,i}(x)\in[0,1].
\end{aligned}
\label{eq:entropy}
\end{equation}
High entropy indicates diffuse attention, whereas low entropy reflects concentrated interactions. Neither extreme guarantees better generation (\cref{sec:scope}); entropy therefore provides a potentially informative, but non-monotonic, quality signal.

\myparagraph{Entropy Aggregation}
\Cref{eq:entropy} takes the entropy of each row before averaging over queries and heads, preserving concentrations that pooling first would obscure. Each attention layer gives its own reading and the two classifier-free guidance~\cite{ho2022cfg} branches are averaged (FLUX.1-dev has one), giving one scalar $E_{b,t}(x)$ per seed, block and step. We ablate this order, pooling the attention distributions before or after computing entropy (\cref{tab:ablation_sel}).

\myparagraph{Efficient Implementation}
Explicit attention matrices incur substantial memory overhead. We instead compute entropy within the existing attention processors. For logits $\ell_j=q^\top\kappa_j/\sqrt{d}$ over key vectors $\kappa_j$ and $p_j=\operatorname{softmax}(\ell)_j$, the row entropy satisfies
$-\sum_j p_j\ln p_j=\operatorname{logsumexp}(\ell)-\sum_j p_j\ell_j$,
where $\sum_j p_j\ell_j=q^\top(\sum_j p_j\kappa_j)/\sqrt{d}$. Our fused hook obtains this expectation through memory-efficient attention~\cite{rabe2021memory,dao2022flashattention} with keys as values, recovering the exact entropy without materialising the attention matrix. The original attention outputs remain unchanged, yielding bit-identical generations. Each monitored layer and step requires one additional attention operation, without extra denoiser passes, decoding or auxiliary networks. The overhead is negligible for \method-Fast and a fraction of a denoising step for \method-Max (\cref{sec:cost}).

\subsection{Two Forms: \method-Fast and \method-Max}
\label{sec:forms}

\myparagraph{Batch-wise Normalisation}
Entropy distributions vary across blocks and steps, so directly combining their readings could overemphasise high-variance features. Since selection concerns relative quality within a prompt, we standardise each block--step reading across the active seed batch $\mathcal{B}_s$ at exit $s$:
\begin{equation}
\tilde{E}_{b,t}(x)=
\frac{E_{b,t}(x)-\mu_{b,t}}
{\sigma_{b,t}+\epsilon},
\quad x\in\mathcal{B}_s,
\label{eq:normalisation}
\end{equation}
where $\mu_{b,t}$ and $\sigma_{b,t}$ are the batch mean and standard deviation, and $\epsilon>0$ ensures numerical stability. This removes shared offsets and normalises feature variability, allowing scoring to focus on seed differences. Each $(b,t)$ with $t\leq s$ remains a separate reading, preserving information across the early denoising trajectory.

\myparagraph{Seed Scoring}
Different blocks and steps capture complementary aspects of the emerging structure, motivating their combination into a scalar seed score. To balance selection quality and computational cost, we introduce these two formulations:
\begin{align}
S_{\mathrm{Fast}}(x;s)
&= \frac{1}{|\mathcal R_s|}
\sum_{(b,t)\in\mathcal R_s}
s_{b,t}\,\tilde E_{b,t}(x),
\label{eq:score}\\
S_{\mathrm{Max}}(x;s)
&= \sum_{b}\sum_{t\le s}
w_{b,t}\,\tilde E_{b,t}(x).
\label{eq:score_max}
\end{align}
Here, $\mathcal R_s$ contains selected block--step pairs, $s_{b,t}\in\{-1,+1\}$ specifies their signs, and $w_{b,t}$ denotes ridge-fitted weights. \method-Fast uses a few equally weighted signed readings, whereas \method-Max combines all available readings. Both are calibrated offline and fixed during inference, requiring no auxiliary evaluator or denoiser training.

\myparagraph{\method-Fast: Sparse Entropy Selection}
Not all entropy readings are equally informative, while monitoring every block increases cost. \method-Fast therefore selects at most five block--step pairs $\mathcal R_s$ through greedy forward selection on a calibration pool. Starting from an empty set, each iteration adds the remaining reading and sign $s_{b,t}\in\{-1,+1\}$ that most improves the within-prompt gain (\cref{eq:gain}), stopping after five selections or when no improvement remains. Signed contributions accommodate the varying relationship between entropy and quality across blocks and steps. The resulting fixed subset requires only a few entropy measurements and an equally weighted signed average at inference.

\myparagraph{\method-Max: Regularised Entropy Integration}
Sparse selection may discard complementary information across the denoising trajectory. \method-Max instead integrates all available readings using \cref{eq:score_max}. Since neighbouring blocks and steps often produce correlated features, unregularised fitting may yield unstable coefficients. We therefore estimate $w_{b,t}$ through ridge regression, which penalises large weights while allowing different contributions and signs. Its regularisation strength is selected by inner cross-validation over prompts. This more expressive formulation provides stronger and more stable selection in our experiments, at additional extraction cost (\cref{sec:cost}). The calibrated weights remain fixed per backbone without modifying the diffusion model.

\subsection{Calibration on Pools of Seeds}
\label{sec:calib}

\myparagraph{Within-prompt Calibration}
\method aims to rank seeds for the same prompt rather than predict absolute quality across prompts, where differences in prompt difficulty may dominate. We therefore calibrate both scoring functions on $P$ prompts, each generated from $N$ seeds with entropy readings and final-image ratings $y$. Let $\mathcal X_p=\{x_{p,i}\}_{i=1}^{N}$ and $\hat{x}_p=\arg\max_{x\in\mathcal X_p}S(x)$. We evaluate selection using the mean within-prompt gain:
\begin{equation}
G=\frac{1}{P}\sum_{p=1}^{P}
\left(
y(\hat{x}_p)-\frac{1}{N}
\sum_{i=1}^{N}y(x_{p,i})
\right).
\label{eq:gain}
\end{equation}
For $k>1$, the first term becomes the mean rating of the top-$k$ selected seeds. As comparisons are confined to each prompt, $G$ directly measures seed-selection quality. It guides greedy selection in \method-Fast and evaluates \method-Max, whose ridge weights are fitted by regularised regression and whose penalty is selected using this gain.

\myparagraph{Calibration Protocol}
We use HPSv2.1~\cite{wu2023hpsv2} as the default target, avoiding human annotation, and also examine direct calibration on human ratings (\cref{sec:humans}). For each backbone, we collect $N=10$ seeds from $P=200$ prompts, recording entropy readings and final-image scores. Both forms use two-fold cross-validation over prompts, preventing calibration--evaluation leakage. For \method-Max, ridge regularisation is chosen by inner cross-validation using \cref{eq:gain}. We additionally evaluate cross-dataset transfer by applying scoring functions to unseen prompt sets without recalibration (\cref{sec:ablations}).

\myparagraph{Prediction vs Ranking}
Attention entropy supports two distinct tasks. \emph{Prediction} standardises readings across images and maximises correlation with human ratings across prompts (\cref{sec:predict}); \emph{ranking} normalises within each seed pool and optimises \cref{eq:gain}. This distinction matters because between-prompt variation accounts for 56--90\% of HPSv2.1 variance in \cref{tab:abss_main}'s pools on SDXL and the DiTs, versus 35--67\% on SD1.4 and SD2.1. Consequently, strong cross-prompt predictors need not rank seeds effectively. Indeed, our best predictive readings yield negligible or negative selection gains, whereas within-prompt calibration consistently improves selection (\cref{sec:supp_pools,sec:supp_human}). Early-exit selectors should therefore be calibrated on seed pools.

\subsection{Live Pruning}
\label{sec:live}

\method denoises $N$ seeds as one batch and progressively discards lower-ranked candidates (\cref{alg:liveseed}). Given exits $\{(s_j,k_j)\}_{j=1}^{m}$, where $s_1<\cdots<s_m<T$ and $N>k_1>\cdots>k_m\geq1$, the available entropy readings are normalised across surviving seeds at each exit. Scores from \cref{eq:score,eq:score_max} rank candidates using only steps $t\leq s_j$, retaining the top $k_j$ without decoding the rest. The number of processed candidate-steps decreases from $NT$ to
\begin{equation}
C = Ns_1 +
\sum_{j=1}^{m-1}k_j(s_{j+1}-s_j)
+k_m(T-s_m).
\label{eq:pruning_cost}
\end{equation}
A single exit $(s,1)$ performs early top-1 selection, while multiple exits allow gradual pruning as attention becomes informative. Savings arise solely from unfinished steps of discarded seeds, without altering surviving trajectories or using an auxiliary evaluator.

\input{tab/tab_abss_main}

\subsection{Why Self- and Joint Attention?}
\label{sec:why_sa}

Most attention-based diffusion analyses examine cross-attention~\cite{tang2023daam,chefer2023attend,ren2024memorization}, which associates spatial queries with prompt tokens but does not directly describe interactions between image regions. Its entropy also depends on competing prompt tokens. In contrast, U-Net self-attention captures spatial interactions involved in establishing the image layout~\cite{tumanyan2023plug}, while MMDiT joint attention additionally incorporates text-conditioned relationships (\cref{sec:predict}). Empirically, cross-attention entropy correlates only weakly and negatively with human ratings on SDXL ($|\rho|\leq0.17$), substantially below self-attention entropy (\cref{sec:supp_robust}). Unlike ABSS's cross-attention mass on subject tokens, \method does not need token extraction, and the two statistics frequently select different seeds (\cref{sec:select}).

%% file: tab/tab_abss_main.tex
\begin{table*}[t]
\centering
\caption{\textbf{Seed selection comparison.} Higher scores indicate better selection. HPSv2.1 is used for calibration, while ImageReward (IR), PickScore and CLIP are held-out metrics. Time ($\times$) denotes cost per selected image relative to a standard generation (lower is better). $\dagger$ indicates latent optimisation or extra evaluation, $*$ auxiliary training, and $^{\S}$ a GPT-5.1 call. Additional results and details are provided in \cref{tab:abss_unets,sec:supp_select}.}
\label{tab:abss_main}
\vspace{-10pt}
\setlength{\tabcolsep}{4pt}
\renewcommand{\arraystretch}{0.86}
\resizebox{\textwidth}{!}{%
\begin{tabular}{c|l|cccc|cccc|cccc|c}
\toprule
\multirow{2}{*}{\textbf{Version}} & \multirow{2}{*}{\textbf{Method}} & \multicolumn{4}{|c|}{\textit{DrawBench}} & \multicolumn{4}{c|}{\textit{InitNO}} & \multicolumn{4}{c|}{\textit{Pick-a-Pic}} & \multirow{2}{*}{\textbf{Time ($\times$)}} \\
\cmidrule{3-6}\cmidrule{7-10}\cmidrule{11-14}
& & \multicolumn{1}{|c}{HPS $\uparrow$} & IR $\uparrow$ & PickScore $\uparrow$ & CLIP $\uparrow$ & HPS $\uparrow$ & IR $\uparrow$ & PickScore $\uparrow$ & CLIP $\uparrow$ & HPS $\uparrow$ & IR $\uparrow$ & PickScore $\uparrow$ & CLIP $\uparrow$ & \\
\midrule
\multirow{7}{*}{XL}
  & \textsc{Random} & 0.2712 & 0.6822 & 21.8708 & 0.2835 &
        0.3147 & 1.3219 & 23.3183 & 0.3034 &
        0.2953 & 0.9543 & 22.1491 & 0.2890 & 1.00 \\
  & \textsc{Golden} & 0.2729 & 0.7250 & 21.8822 & 0.2864 &
        0.3195 & 1.3808 & 23.4081 & \textbf{0.3038} &
        0.2980 & 0.9868 & 22.1884 & 0.2909 & 4.33$^{\dagger}$ \\
  & \textsc{NPNet} & 0.2737 & 0.6597 & 21.9228 & 0.2837 &
        0.3190 & 1.3936 & 23.4641 & 0.3015 &
        0.2981 & 1.0032 & 22.2335 & 0.2889 & \textbf{1.01}$^{\dagger *}$ \\
  & \textsc{CoRe}$^2$ & 0.2776 & 0.7424 & 21.8868 & \textbf{0.2870} &
        0.3175 & 1.3631 & 23.2967 & 0.3033 &
        0.2994 & 0.9798 & 22.1291 & 0.2897 & 1.09$^{\dagger *}$ \\
  & \textsc{ABSS} & 0.2709 & 0.6525 & 21.8154 & 0.2842 &
        0.3143 & 1.3124 & 23.3234 & 0.3027 &
        0.2974 & 1.0182 & 22.2233 & 0.2902 & 1.47$^{\S}$ \\
  \cmidrule{2-15}
  & \textsc{LiveSeed-Fast} & 0.2755 & \textbf{0.7439} & \textbf{21.9278} & 0.2851 &
        0.3193 & 1.3829 & 23.3947 & 0.3030 &
        0.2992 & 0.9752 & 22.2312 & \textbf{0.2920} & 1.20 \\
  & \textsc{LiveSeed-Max} & \textbf{0.2792} & \textbf{0.8034} & \textbf{21.9664} & 0.2829 &
        \textbf{0.3257} & \textbf{1.4659} & \textbf{23.5189} & 0.3033 &
        \textbf{0.3034} & \textbf{1.0508} & \textbf{22.2824} & \textbf{0.2914} & 1.71 \\
\midrule
\multirow{7}{*}{3.5-L}
  & \textsc{Random} & 0.2979 & 1.1892 & 22.3817 & 0.2913 &
        0.3313 & 1.8065 & 23.6697 & 0.3031 &
        0.3180 & 1.2085 & 22.4346 & 0.2833 & 1.00 \\
  & \textsc{Golden} & 0.3005 & 1.2158 & 22.4101 & \textbf{0.2932} &
        0.3360 & 1.7967 & 23.7256 & 0.3030 &
        0.3184 & 1.2026 & 22.4298 & 0.2835 & 4.33$^{\dagger}$ \\
  & \textsc{CoRe}$^2$ & 0.2987 & 1.1654 & 22.3087 & 0.2915 &
        0.3305 & 1.8038 & 23.5701 & 0.3033 &
        0.3163 & 1.1947 & 22.3242 & 0.2843 & \textbf{1.03}$^{\dagger *}$ \\
  & \textsc{Probe-Select} & 0.2964 & 1.1704 & 22.3808 & 0.2925 &
        0.3295 & \textbf{1.8180} & 23.6322 & 0.3037 &
        0.3163 & 1.2190 & 22.3403 & 0.2825 & 1.46$^{*}$ \\
  & \textsc{ABSS} & 0.2996 & 1.1791 & 22.3940 & 0.2907 &
        0.3353 & 1.8110 & 23.6684 & \textbf{0.3040} &
        0.3208 & 1.2251 & 22.5078 & \textbf{0.2858} & 1.48$^{\S}$ \\
  \cmidrule{2-15}
  & \textsc{LiveSeed-Fast} & \textbf{0.3016} & 1.2014 & \textbf{22.4150} & 0.2913 &
        \textbf{0.3367} & 1.8142 & \textbf{23.7362} & 0.3031 &
        \textbf{0.3210} & 1.1933 & \textbf{22.5123} & 0.2836 & 1.23 \\
  & \textsc{LiveSeed-Max} & \textbf{0.3048} & \textbf{1.2321} & \textbf{22.4713} & 0.2913 &
        \textbf{0.3384} & 1.8131 & \textbf{23.7461} & 0.3032 &
        \textbf{0.3229} & \textbf{1.2443} & \textbf{22.5317} & 0.2843 & 2.03 \\
\midrule
\multirow{6}{*}{\makecell{Hunyuan\\DiT}}
  & \textsc{Random} & 0.2837 & 0.7889 & 21.7169 & 0.2607 &
        0.3364 & 1.7663 & 23.7077 & 0.3064 &
        0.3076 & 1.1611 & 22.1784 & 0.2745 & 1.00 \\
  & \textsc{Golden} & 0.2865 & \textbf{0.8273} & 21.7709 & 0.2609 &
        0.3395 & \textbf{1.7787} & \textbf{23.7580} & \textbf{0.3083} &
        0.3078 & \textbf{1.1592} & 22.1817 & 0.2748 & 4.33$^{\dagger}$ \\
  & \textsc{NPNet} & 0.2846 & 0.8045 & 21.7027 & 0.2600 &
        0.3367 & 1.7475 & 23.7211 & 0.3059 &
        0.3077 & 1.1380 & 22.1727 & 0.2740 & \textbf{1.00}$^{\dagger *}$ \\
  & \textsc{ABSS} & 0.2849 & 0.8173 & 21.7369 & \textbf{0.2621} &
        0.3375 & 1.7606 & 23.7100 & 0.3061 &
        0.3058 & 1.1440 & 22.1575 & 0.2754 & 1.47$^{\S}$ \\
  \cmidrule{2-15}
  & \textsc{LiveSeed-Fast} & 0.2863 & 0.8095 & 21.7655 & 0.2613 &
        0.3385 & 1.7596 & 23.7316 & 0.3082 &
        \textbf{0.3085} & 1.1486 & \textbf{22.2210} & \textbf{0.2757} & 1.23 \\
  & \textsc{LiveSeed-Max} & \textbf{0.2874} & 0.8041 & \textbf{21.7711} & 0.2597 &
        \textbf{0.3408} & 1.7727 & 23.7164 & 0.3072 &
        \textbf{0.3100} & 1.1391 & \textbf{22.2044} & 0.2751 & 1.95 \\
\midrule
\multirow{5}{*}{FLUX}
  & \textsc{Random} & 0.2953 & 0.8926 & 22.0848 & 0.2693 &
        0.3350 & 1.7183 & 23.8515 & 0.2947 &
        0.3118 & 1.0108 & 22.3055 & 0.2672 & 1.00 \\
  & \textsc{Golden} & 0.2950 & 0.9076 & 22.0323 & 0.2698 &
        0.3369 & 1.7157 & 23.8694 & 0.2945 &
        0.3107 & 0.9945 & 22.2509 & 0.2666 & 4.33$^{\dagger}$ \\
  & \textsc{ABSS} & 0.2951 & 0.9026 & 22.0745 & 0.2685 &
        0.3377 & 1.7299 & 23.8919 & \textbf{0.2951} &
        0.3121 & 0.9680 & 22.2666 & 0.2656 & 1.47$^{\S}$ \\
  \cmidrule{2-15}
  & \textsc{LiveSeed-Fast} & \textbf{0.2972} & 0.8954 & \textbf{22.1158} & 0.2690 &
        \textbf{0.3385} & \textbf{1.7387} & \textbf{23.8968} & 0.2950 &
        \textbf{0.3127} & \textbf{1.0251} & \textbf{22.3415} & \textbf{0.2673} & \textbf{1.23} \\
  & \textsc{LiveSeed-Max} & \textbf{0.3012} & \textbf{0.9438} & \textbf{22.1633} & \textbf{0.2704} &
        \textbf{0.3402} & \textbf{1.7331} & \textbf{23.9158} & 0.2947 &
        \textbf{0.3155} & \textbf{1.0173} & \textbf{22.2901} & \textbf{0.2681} & 1.79 \\
\bottomrule
\end{tabular}
}
\vspace{-16pt}
\end{table*}

%% file: sec/4_experiments.tex
\section{Experiments}
\label{sec:experiments}

\myparagraph{Setup}
We evaluate \method on six diffusion backbones: SD1.4, SD2.1~\cite{rombach2022ldm}, SDXL~\cite{podell2023sdxl}, SD3.5-Large~\cite{esser2024sd3}, Hunyuan-DiT~\cite{li2024hunyuandit} and FLUX.1-dev~\cite{flux2024}. For comparisons with existing methods, we follow ABSS's protocol: 50 Euler steps (Hunyuan-DiT: its own scheduler), guidance 7.5 and ten released seeds per prompt, retaining three, across DrawBench~\cite{saharia2022imagen}, InitNO~\cite{guo2024initno} and Pick-a-Pic~\cite{kirstain2023pickapic} (\cref{sec:supp_select}). Compute-matched comparisons use SD1.4, SDXL and FLUX.1-dev at 30 steps (28 on FLUX.1-dev), with pools of 50 seeds on 200 DrawBench prompts; additional models, including SD3.5-Large Turbo and Qwen-Image~\cite{wu2025qwenimage}, are evaluated in \cref{sec:supp_pools}. We use HPSv2.1 for calibration and evaluate on held-out metrics, including ImageReward, PickScore, CLIP, HPSv3~\cite{ma2025hpsv3}, VQAScore, TIFA, CAS~\cite{hong2024cas} and Qwen3-VL-32B~\cite{qwen3vl2025}. Human evaluation comprises an expert study of 800 images from SDXL and SD3.5-Medium on TIFA~\cite{hu2023tifa} and T2I-CompBench++~\cite{huang2025t2icompbench} prompts, a crowd study of \ResHumanRatings\ ratings across \ResHumanImages\ images, and an expert-ranked benchmark of 3,003 SD1.4 prompts. We report per-comparison 95\% bootstrap confidence intervals and measure runtime on an A100-80GB GPU unless stated otherwise.

\subsection{Seed Selection}
\label{sec:select}

We investigate whether \method selects better seeds than existing seed selectors and noise optimisers. Following ABSS's protocol~\cite{zhang2026abss}, we rerun baselines using the same prompts, seeds and backbones. Seed selectors, including Golden~\cite{xu2025goodseed}, Probe-Select~\cite{guo2026probeselect} and ABSS, rank identical candidate images, whereas methods that change the sample, the noise network NPNet~\cite{zhou2025goldennoise} and CoRe$^2$'s guidance~\cite{shao2025core2} in \cref{tab:abss_main} and the latent optimisers Attend-and-Excite~\cite{chefer2023attend}, InitNO~\cite{guo2024initno} and Noise Diffusion~\cite{miao2025noisediffusion} on SD1.4 and SD2.1 (\cref{tab:abss_unets}), are evaluated by their gains over unmodified generations from the same seeds. Other baselines are evaluated where released implementations are available (\cref{sec:supp_select}). \method-Fast reads up to step 5, while \method-Max selects its exit from steps 3--12 through nested cross-validation. Both are calibrated on HPSv2.1 and evaluated on held-out ImageReward, PickScore and CLIP. Results for SDXL and three DiTs appear in \cref{tab:abss_main}, with SD1.4 and SD2.1 in \cref{tab:abss_unets}.

Across all six backbones, \method-Max outperforms ABSS in \ResTOneAbssHeld\ of \ResTOneHeldCells\ held-out comparisons (\ResTOneAbss\ of \ResTOneCells\ with HPSv2.1), significantly in \ResTOneSigAbssHeld\ (\ResTOneSigAbss), and is never significantly worse. It also exceeds methods of comparable NFE in \ResTOneEq\ cells (\ResTOneEqHeld\ held out) and all competitors, including expensive latent optimisers, in \ResTOneAll\ (\ResTOneAllHeld\ held out). Most remaining cells are CLIP cells or U-Net cells won by latent optimisers, which change the latent rather than select (\cref{sec:supp_unets}). Under identical exits and seed pools, changing the attention statistic and its readout, \method-Max surpasses ABSS in \ResEFourHeld\ of \ResEFourHeldN\ held-out comparisons. ABSS's weak within-pool rank correlation with \method-Fast (\ResAbssRhoRange) and limited agreement on the top seed (\ResAbssTopRange; chance \ResAbssChance) indicate complementary signals (\cref{sec:supp_h2h}). Overall, \method-Max provides the most consistent seed selection among the evaluated methods without requiring an auxiliary evaluator, denoiser training or prompt-token extraction.

\begin{figure*}[!t]
\centering
\includegraphics[width=\textwidth]{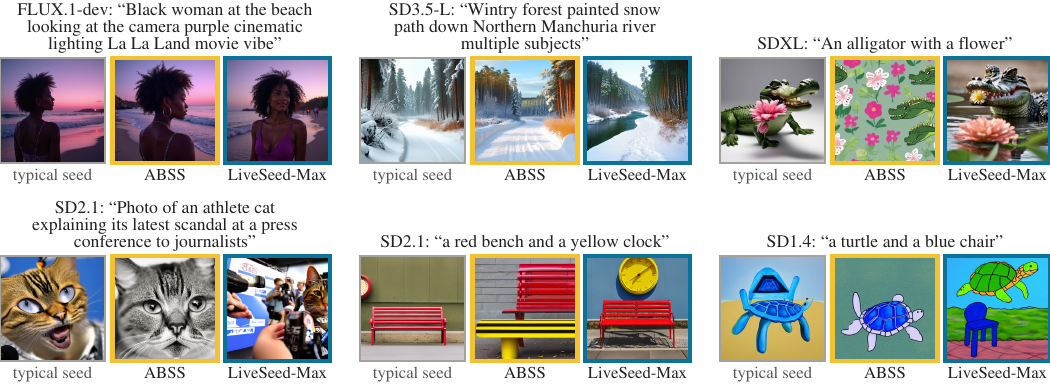}
\vspace{-22pt}
\caption{\textbf{Which seed?} Qualitative comparison of a typical seed (median held-out ImageReward), ABSS's top pick, and \method-Max's top pick across six prompts (\cref{tab:abss_main,tab:abss_unets}). In these examples, ABSS misses subjects or attributes, while \method-Max keeps a coherent composition. Additional examples with human ratings are provided in \cref{sec:supp_qual}; quantitative analysis is in \cref{sec:ablations}.}
\vspace{-18pt}
\label{fig:qualitative}
\end{figure*}

We further examine the visual differences between seeds selected by competing methods. Using identical seed pools across different diffusion backbones, we compare a typical seed, ABSS's selection and \method-Max's selection (\cref{fig:qualitative}). The selected examples show that ABSS occasionally omits subjects, repeats objects or neglects prompt attributes, whereas \method-Max preserves more coherent compositions and spatial relationships. Additional human-rated comparisons are provided in the supplementary material. These qualitative observations support the quantitative findings and suggest that early attention entropy captures aspects of scene organisation beyond subject presence.

\subsection{Cost vs Quality}
\label{sec:cost}

We evaluate whether \method reduces inference time while maintaining seed-selection quality. Following ABSS's protocol, we measure time per selected image on an A100 GPU across different exit steps, including ABSS's language-model call (median 1.04\,s per prompt), with held-out ImageReward measuring quality. In \cref{tab:abss_main,tab:abss_unets}, \method-Fast takes less time than ABSS, Probe-Select and Golden on every backbone, while \method-Max's quality-first operating point costs \ResCostMaxTableOneX\ ABSS's time. At step 5 of 50, \method is faster than ABSS for both forms on every backbone of \cref{fig:cost}, with \method-Fast requiring \ResCostFastExitFiveX\ and \method-Max \ResCostMaxExitFiveX\ of ABSS's time, while outperforming it on ImageReward in \ResCostExitFiveBetter\ of \ResCostExitFiveN. At step 3, the overhead over generating a random seed is only \ResCostFastOverheadThree\ for \method-Fast and \ResCostMaxOverheadThree\ for \method-Max, compared with \ResCostAbssOverhead\ for ABSS. These results demonstrate that early attention-based selection offers a favourable quality--efficiency trade-off without auxiliary evaluation.

We further compare \method with full best-of-$N$ and preview-based selection at matched computational budgets. Using the first ten seeds of the 50-seed pools on SD1.4, SDXL and FLUX.1-dev, we evaluate selection quality against random seeds and the best achievable seed, while accounting for generation cost. As shown in \cref{tab:select}, on FLUX.1-dev, even a decoded preview scored by HPSv2.1 itself closes only \ResFluxPrevHPSTwo\ of the HPSv2.1 best-of-ten gap at step 2, whereas \method-Max, fitted to HPSv2.1 on other prompts, closes \ResEarlyFLUXThree\ at step 3 and \ResEarlyFLUXSix\ at step 6. Moreover, selecting from ten seeds requires only \ResCostTopOneX\ the time of a single generation, compared with \ResCostBestOfTenX\ for full generation and evaluation, with substantially lower memory overhead (\cref{sec:supp_cost}). Although reward-based best-of-$k$ can outperform \method at equal compute, our approach enables efficient early selection without decoding or auxiliary evaluators.

\begin{figure}[t]
\centering
\includegraphics[width=\columnwidth]{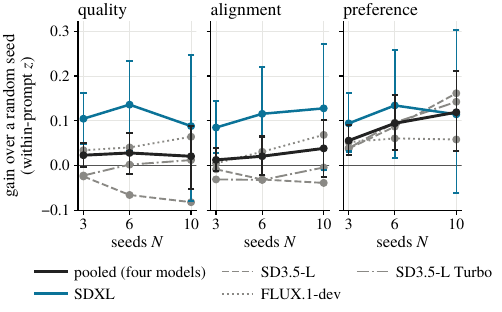}
\vspace{-22pt}
\caption{\textbf{Human preference across seed pools.} Gain of \method-Max over random selection in image quality, prompt alignment, and preference across seed pool sizes $N$, measured in within-prompt $z$ units. Error bars show 95\% confidence intervals for pooled and SDXL results. Detailed results are in \cref{tab:human_study}.}
\vspace{-20pt}
\label{fig:people}
\end{figure}

\begin{figure*}[!t]
\centering
\includegraphics[width=\textwidth]{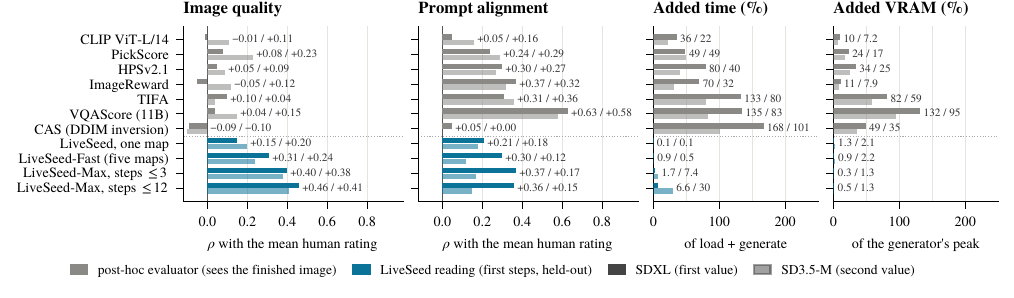}
\vspace{-20pt}
\caption{\textbf{Early prediction of human ratings.} Left: Spearman $\rho$ with mean expert ratings (400 images per model; dark SDXL, light SD3.5-M). Grey: post-hoc evaluators on finished images; blue: \method readings from early steps, held out (two folds). \method-Max is above all seven evaluators on image quality but below VQAScore on alignment. Right: added cold-start time and peak VRAM (one H200, \cref{sec:supp_cost}). Full results in \cref{sec:supp_pred}.}
\vspace{-18pt}
\label{fig:prediction}
\end{figure*}

\subsection{Human Evaluation}
\label{sec:humans}

We investigate whether \method selects seeds preferred by humans rather than merely improving automatic evaluation scores. 
As shown in \cref{fig:people}, \method-Max significantly improves quality, alignment and preference on SDXL for $N=3$ and $6$, although gains at $N=10$ are not significant. Across all models, preference improves by \ResHumanPooledPrefTen\ $z$ at $N=10$, with \ResHumanPooledFirstPick\ first-choice selections versus 10\% for random seeds. These results demonstrate that early attention-based selection can improve human preference without human-based calibration.

We further assess whether \method generalises to independent expert judgements and requires human annotations for calibration. We calibrate on half of 3,003 expert-ranked prompts from ImageRewardDB~\cite{xu2023imagereward} and DiffusionDB~\cite{wang2023diffusiondb} and test on the other half, and separately calibrate \method-Max using up to 900 crowd ratings. As shown in \cref{fig:humanrank}, \method-Max significantly improves all four expert evaluation targets, whereas ABSS shows no significant gains. Although reward-based selectors perform better, \method's gains on all four targets remain significant after the ratings are residualised on HPSv2.1. Moreover, human-based calibration shows no significant improvement over HPSv2.1 at any of six annotation budgets on either target for SDXL, SD3.5-L and FLUX.1-dev (\cref{sec:supp_human}), although wide confidence intervals prevent establishing equivalence. Together, these findings support human-relevant seed selection; the crowd gains need no human annotations.

\begin{figure}[t]
\centering
\includegraphics[width=\columnwidth]{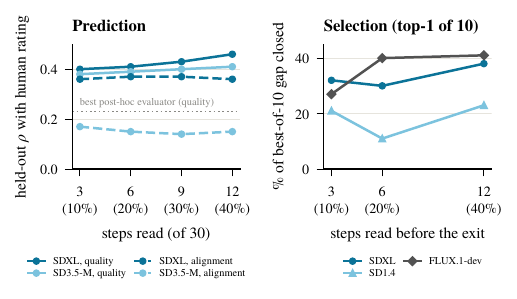}
\vspace{-22pt}
\caption{\textbf{Early prediction and seed selection.} Left: held-out Spearman $\rho$ with expert ratings using the first $k$ of 30 denoising steps. Right: fraction of the HPSv2.1 best-of-10 gap closed by \method-Max (calibrated on HPSv2.1 over other prompts) at exit step $k$ on DrawBench. All gains over a random seed are significant. }
\vspace{-20pt}
\label{fig:earliness}
\end{figure}

\subsection{Early Rating Prediction}
\label{sec:predict}

We investigate whether early attention entropy predicts human judgements of completed images. Using 400 expert-rated images each from SDXL and SD3.5-Medium, we fit ridge regressors on readings from the first three denoising steps, evaluated through two-fold cross-validation. 
\Cref{fig:prediction} demonstrates that early attention entropy predicts perceived image quality before generation finishes, above all seven post-hoc evaluators, although alignment prediction remains less competitive.

We further examine when this signal emerges and what aspects of quality it captures. We vary the observation steps, control for prompt difficulty using CLIP embeddings, and analyse correlations across compositional categories. As shown in \cref{fig:earliness,sec:supp_pred}, entropy retains partial correlations of 0.33 and 0.29 with image quality after controlling for prompt embeddings, while extending observations to twelve steps yields $\rho$ \ResPredMaxIQSDXL\ and \ResPredMaxIQSDM. On SDXL, the alignment correlation of one map is significant for non-spatial relations (\ResCatNonSpatial), attributes (\ResCatAttribute) and locations (\ResCatLocation), but negligible for counting (\ResCatCounting; \cref{sec:scope}). Within-prompt correlations remain near zero, motivating separate ranking calibration (\cref{sec:calib}). Overall, early entropy captures structural information beyond prompt difficulty, but is less informative about precise object counts.

%% file: sec/5_conclusion.tex
\section{Limitations}
\label{sec:limitations}

\enlargethispage{\baselineskip}\method is live in a modest sense: the seeds run as one batch and the losers stop at the exit, so the saving is their unfinished steps, about eight images in ten on a thirty-step model, not a faster sampler; on the four-step SD3.5-Large Turbo the exit is step 1 of 4 and the gain is level with cheap evaluator picking (\cref{sec:supp_pools}). It does not beat an evaluator at equal compute: on metrics it never saw, finishing two images and keeping the better by PickScore ties or beats it on every model, and at larger budgets best-of-$k$ with a reward model is ahead (\cref{sec:supp_pools}); our claim is the evaluator-free setting, no second model in memory, no reward to hack, no API call, and the best of the methods that share those constraints. Each backbone is calibrated on its own pool, a few hundred prompts scored by a public evaluator, and generators without a softmax attention, such as linear-attention SANA~\cite{xie2025sana}, are out of reach; the gains are strongest on SDXL, SD3.5-L and FLUX.1-dev, smaller on SD1.4, SD2.1 and Hunyuan-DiT, and on the crowd ratings FLUX.1-dev and Turbo do not clear zero alone. And it measures layout, not atoms: a wrong count of well-formed objects or an attribute resolved late in the trajectory does not register, and on GenEval~2 the reading recovers little of the seed's effect, so a pipeline that needs atom-level adherence should let \method prune the structurally broken seeds for free and spend its evaluator on the survivors (the cascade of \cref{sec:supp_pools}).

\section{Conclusion}
\label{sec:conclusion}

\enlargethispage{\baselineskip}A diffusion model's own attention, read in the first denoising steps, carries a signal of how people will judge the finished image: the best early predictor of expert image-quality ratings we know of, a competitive predictor of prompt alignment on SDXL, and, calibrated on pools of seeds, a selector that is above ABSS in \ResTOneAbssHeld\ of \ResTOneHeldCells\ held-out cells under its protocol on six backbones, its fast form at \ResCostFastExitFiveX\ ABSS's time and a fraction of the iterative latent optimisers'. Two findings should outlast the numbers: correlation across prompts and ranking within a prompt are different calibrations, and any early-exit selector must use the second; and what the attention knows early is the structure of the image, not its atoms. As it changes nothing about the image, the reading is also a cheap outcome signal for training and distilling the few-step models that are replacing the ones we tested; we leave that to future work and release the ratings, pools, settings and hooks.

%% file: sec/6_llmstatement.tex
\section*{LLM Usage Statement} %
\label{llmstatement}

Anthropic's Claude Opus 5.5 and Fable 5.1 were used through Claude Code in VS Code to assist with HPC Slurm scheduling, script development, statistical analysis design, manuscript review, proofreading, reference checking, and LaTeX formatting. Figures were designed by the authors; several plotting scripts were written or edited with Claude. The manuscript was initially drafted by humans, but later polished with assistance from Claude Fable 5.1. Google's Gemini 5.1 Pro and OpenAI GPT-6.1 Sol were also used to check the paper for feedback and errors checking after completion.

%% file: sec/X_suppl.tex
\clearpage
\maketitlesupplementary
\appendix

\setcounter{algorithm}{0}
\renewcommand{\thealgorithm}{\Alph{algorithm}}

\setcounter{figure}{0}
\renewcommand{\thefigure}{\Alph{figure}}

\setcounter{table}{0}
\renewcommand{\thetable}{\Alph{table}}

\renewcommand{\dblfloatpagefraction}{0.8}
\makeatletter\setlength{\@dblfptop}{0pt}\setlength{\@dblfpbot}{0pt plus 1fil}\setlength{\@fptop}{0pt}\setlength{\@fpbot}{0pt plus 1fil}\makeatother

\begin{algorithm}[t]
\caption{\method for one prompt. All $N$ seeds are denoised together. At each exit step $s_j$, each surviving seed's readings are normalised over the batch and scored with the calibrated score $S$, and the top $k_j$ seeds are kept. Only the survivors are denoised to the end and decoded.}
\label{alg:liveseed}
\small
\begin{algorithmic}[1]
\Require Prompt $P$; $N$ seeds; denoising steps $T$; exits
$(s_j,k_j)_{j=1}^{m}$; calibrated score $S(x;s)$
\State $\mathcal B \gets$ batch of $N$ initial latents
\For{$t=1,\ldots,T$}
    \State Denoise $\mathcal B$; record $E_{b,t}(x)$ for $x\in\mathcal B$
    \If{$t=s_j$ for some exit $j$}
        \State Normalise readings over $\mathcal B$
        \State Compute $S(x;s_j)$ for each $x\in\mathcal B$
        \State $\mathcal B\gets\operatorname{TopK}_{k_j}
        (\mathcal B,S)$
    \EndIf
\EndFor
\State \Return $\operatorname{Decode}(\mathcal B)$
\end{algorithmic}
\end{algorithm}

\section*{Clarifications}
\label{sec:supp_updates}
The main paper's \cref*{eq:entropy} is the per-row entropy, which every result of the main tables under ABSS's protocol and every transformer result reads; on the two SD1.4 and SD2.1 U-Nets, the results on our own pools and on human ratings read the entropy of the pooled row instead, a different feature (\cref{sec:supp_pools} gives both formulas and the results that use each). The hook leaves every attention output unchanged, so a generation is bit-identical to an unhooked one at the same batch; a pool that shrinks between exits need not reproduce the full batch bit for bit, and live runs pick the same seed as the offline replay on most but not all prompts (\cref{sec:supp_pools}).

\section{Qualitative examples }
\label{sec:supp_qual}

\begin{figure*}[tp]
\centering
\includegraphics[width=\textwidth]{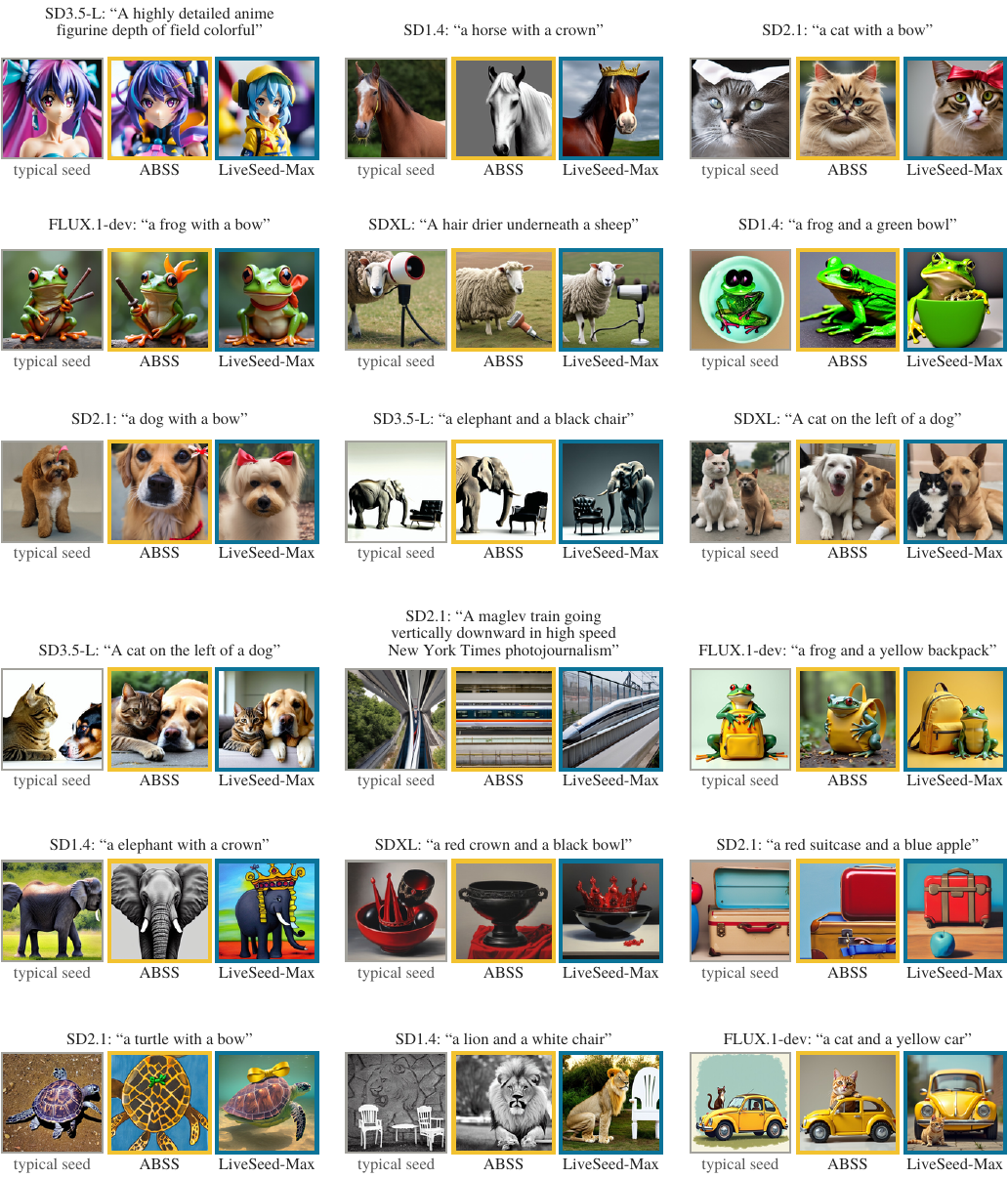}
\vspace{-6pt}
\caption{\textbf{More picks under ABSS's protocol (1 of 2).} For 18 prompts of the pools of \cref*{tab:abss_main} and \cref{tab:abss_unets}: a typical seed (grey), the seed ABSS keeps first (gold; GPT-5.1 core tokens) and the seed \method-Max keeps first (dark blue). Chosen among prompts where \method-Max's pick leads on both held-out evaluators, so favourable cases rather than a random sample, and not human-rated; selection and settings in \cref{sec:supp_qual}. }
\label{fig:app_qual_1}
\end{figure*}

\begin{figure*}[tp]
\centering
\includegraphics[width=\textwidth]{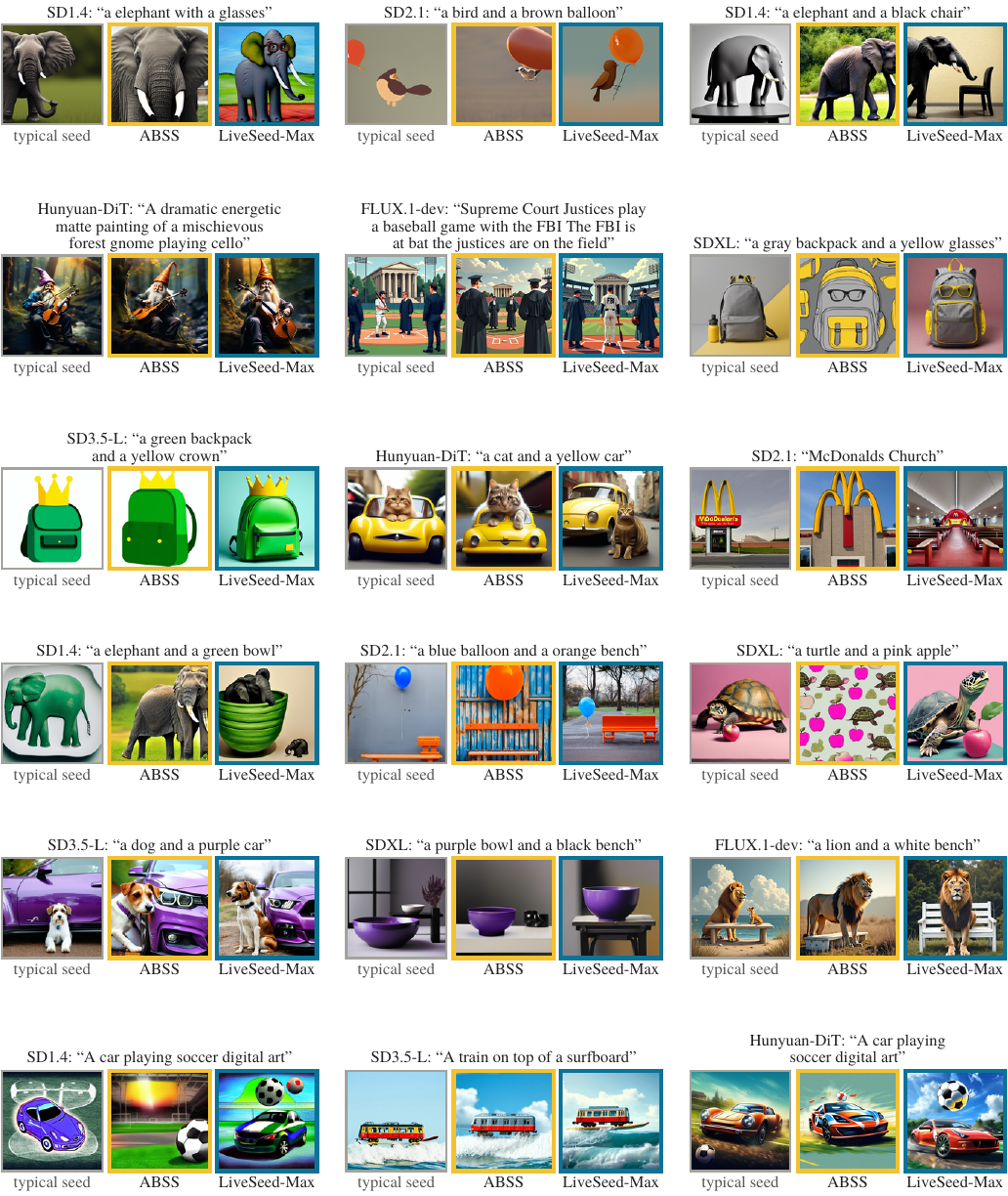}
\vspace{-6pt}
\caption{\textbf{More picks under ABSS's protocol (2 of 2).} As \cref{fig:app_qual_1}, for 18 further prompts: a typical seed (grey), the seed ABSS keeps first (gold) and the seed \method-Max keeps first (dark blue), chosen among prompts where \method-Max's pick leads on both held-out evaluators, so favourable cases rather than a random sample. }
\label{fig:app_qual_2}
\end{figure*}

\begin{figure*}[t]
\centering
\includegraphics[width=\textwidth]{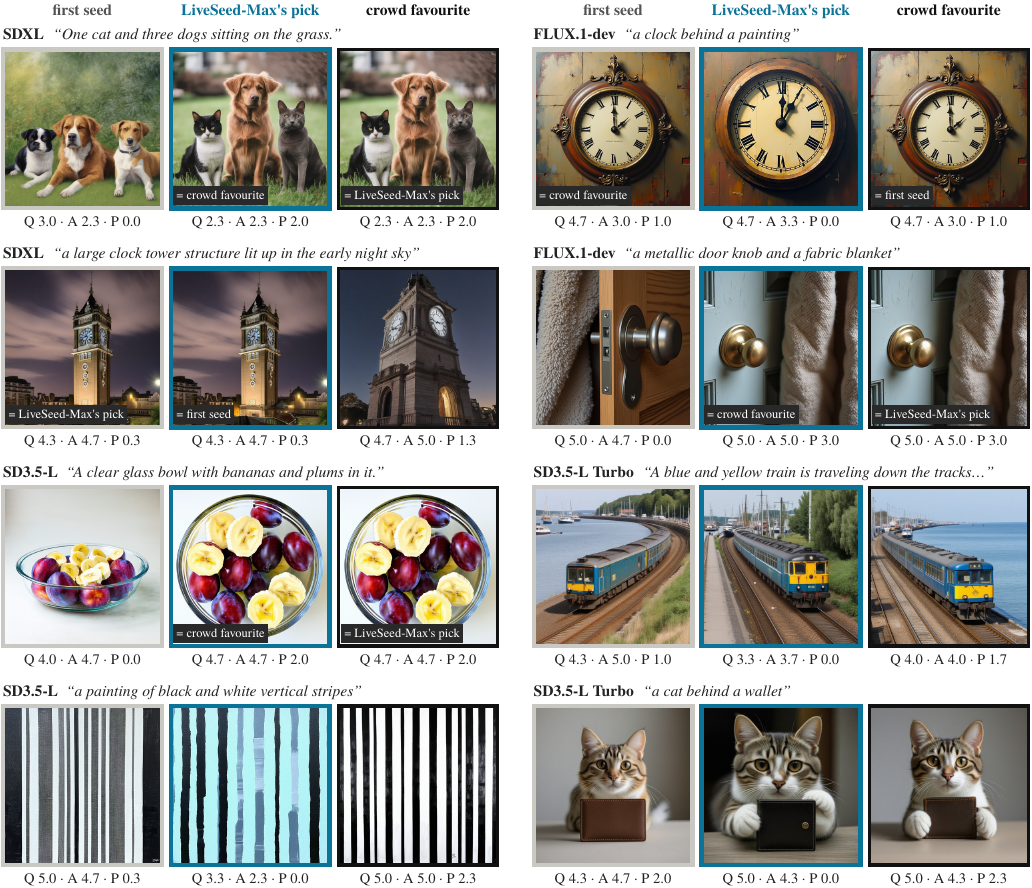}
\vspace{-6pt}
\caption{\textbf{Crowd-study examples with their human ratings.} Eight prompts of the crowd study (\cref{sec:supp_human}), two per model, each with three of its ten seeds: the pool's first seed (grey), \method-Max's pick from the ten (dark blue; the out-of-fold pick that \cref{tab:human_study} scores at $N\!=\!10$, calibrated on HPSv2.1, exit at step 3 of 30, of 28 on FLUX.1-dev, step 1 of 4 on Turbo; the most frequent pick over the five cross-validation repetitions) and the crowd favourite (black; the seed with the most preference points, 3, 2 and 1 for a rater's first, second and third choice of the ten, ties broken by the higher sum of the two ratings). Under each image: the three-rater mean image quality (Q) and prompt alignment (A) on 1--5, and the mean preference points (P, 0--3) of three other raters. An image that fills two places is shown in both and tagged. The prompts were chosen by a fixed rule that reads no rating and no pick: the 120 rated prompts in a seeded random order, skipping any that asks for rendered text or has sexual or disturbing content (none was skipped), the first two shown on SDXL, the next two on SD3.5-L, then FLUX.1-dev, then SD3.5-L Turbo. They are therefore not selected by outcome: \method-Max's pick is the crowd favourite in three of the eight rows and the first seed in one, and it receives no preference points in four. }
\label{fig:crowd_examples}
\end{figure*}

The main paper's pointer to human-rated comparisons is met by \cref{fig:crowd_examples}, eight crowd-study prompts shown with each image's ratings, and by the crowd study as a whole, whose ratings are per seed (\cref{sec:supp_human}): every image of its ten-seed pools on four models carries three ratings in the released data, and \cref{tab:human_study} gives the selection results on them. \Cref{fig:app_qual_1,fig:app_qual_2} are illustrations chosen with automatic metrics and carry no human ratings: 36 further prompts in the format of \cref*{fig:qualitative}, from the pools of \cref*{tab:abss_main} and \cref{tab:abss_unets} on all six backbones. Each set shows three of a prompt's ten images: the seeds ABSS (gold) and \method-Max (dark blue) keep first, both exactly as in those tables (\cref{sec:supp_select}), so every pick is out of fold, and a typical seed (grey), the one with the median held-out ImageReward among the seeds that neither method picks. The sets were chosen manually, leaving out prompts that ask for rendered text or have sexual or disturbing content. The counts over all prompt--backbone pairs are in \cref{sec:ablations}. In several sets ABSS's pick drops one of the two requested objects (the crown, the bow, the chair) or tiles the subjects into a pattern, while \method-Max's shows both in one scene; in others both picks follow the prompt and they differ in composition and finish.

\section{Seed selection under ABSS's protocol }
\label{sec:supp_select}

Under ABSS's protocol, in \cref*{tab:abss_main,tab:abss_unets}, the head-to-head counts below, the cost figures of \cref{sec:supp_cost} and the qualitative comparisons of \cref*{fig:qualitative} and \cref{fig:app_qual_1,fig:app_qual_2}, ABSS is the paper-exact statistic with core tokens extracted by GPT-5.1, and its time includes the LLM call. On our own ten-seed pools (\cref{sec:supp_pools}), the judge's grades and the expert-ranked benchmark (\cref{sec:supp_human}) and GenEval~2 (\cref{sec:supp_scope}), ABSS uses the same GPT-5.1 core tokens, with its statistic read on those pools' 30-step schedules as described in \cref{sec:supp_pools}.

\paragraph{Protocol.}
50 Euler steps (Hunyuan-DiT: its own scheduler), guidance 7.5, fp16 (FLUX.1-dev bf16; ABSS's authors' fp32 changes no result in a 40-prompt check), $512^2$ on SD1.x, $768^2$ on SD2.1, $1024^2$ on SDXL, SD3.5-Large and FLUX.1-dev (the authors' table's size; the released code ships $512^2$), and Hunyuan-DiT at $1024^2$; the same ten seeds for every prompt (the released code's pool for base seed 11; \texttt{seeds/} in the archive); readings logged at steps 1--20 of 50; DrawBench in ABSS's text scored on prompts 101--200, InitNO (the 276 Attend-and-Excite prompts) 101--276, and Pick-a-Pic on ABSS's 100 prompts scored on 51--100 (the first halves are Golden's validation split. On InitNO, whose pool holds only prompts 101--276, Golden validates by a two-fold swap over alternate prompts).

\newpage
\paragraph{Calibration.}
\Cref{tab:abss} sets the two statistics side by side. Terms used below: a \emph{reading} is the entropy of one attention block at one step, one scalar per seed; a \emph{map}, in `one map' and `five maps', is one such reading, and a \emph{single map} is the one reading chosen on the calibration prompts, called the \emph{hotspot} when it is chosen for predicting ratings; \method-Fast's \emph{five maps} are an equal-weight, signed subset of at most five readings; and \method-Max's \emph{ridge} weights every reading up to its exit. Both forms are calibrated on HPSv2.1 and two-fold cross-validated over prompts, so a prompt is never scored by a form fitted on it. Folds are assigned by prompt identifier, alternately within each prompt set; no prompt string occurs twice within or across the three sets, so no prompt is in both folds. \method-Fast's five maps are chosen per prompt set and read up to step 5, half of ABSS's exit (step 10); \method-Max is one ridge per model, fitted on the three prompt sets pooled, with its exit chosen per backbone and calibration fold from steps 3--12 by nested cross-validation on the calibration prompts. We also scored inferior alternatives (the five maps read up to ABSS's exit, step 10, or pooled per model or chosen on the other two prompt sets, a ridge per prompt set, fixed exits at step 10 or 12); they are not shown.

\paragraph{Shared seeds.}
The cross-validation holds out prompts but not seeds: under ABSS's protocol, every prompt uses the same ten seeds, so a fitted form could in principle learn which seeds tend to score well rather than read the image being formed. \textsc{Golden} measures what seed identity alone is worth, since it keeps for every test prompt the three seeds that were best on the validation prompts. Averaged over the 18 pools of \cref*{tab:abss_main} and \cref{tab:abss_unets}, it gains $+0.0035$ HPSv2.1 over \textsc{Random} ($+0.0065$ on SD1.4 and SD2.1), against $+0.0075$ for \method-Max, which is above \textsc{Golden} on HPSv2.1 in all 18 pools and in 41 of the 54 held-out cells, and $+0.0041$ for \method-Fast, which is above it in 11 pools and 26 held-out cells and on SD1.4 and SD2.1 is below it on average ($+0.0061$). On our own pools (\cref{sec:supp_pools}) no two prompts share a seed, so there is no seed identity to learn, and all three forms (one map, five maps and the ridge) still gain on each of the \ResRunsN\ ten-seed runs of \cref{fig:runs} with intervals clear of zero.

\paragraph{Which methods we rerun.}
Apart from ABSS, which we implement from its paper on all six backbones (described below), we rerun a method only on the backbones its authors released an implementation for, using their code and weights unchanged. This rules out two of ABSS's baselines, neither with released code: Noise Selection \cite{qi2024noises} (SDXL and SDXL-Turbo only; a preprint, withdrawn from ICLR 2025) and ANSE \cite{kim2026anse} (a video method). NPNet \cite{zhou2025goldennoise} and CoRe$^2$ \cite{shao2025core2} each need a network trained for the specific generator (NPNet's noise network, CoRe$^2$'s refine model), so they appear only on the backbones their authors released one for: NPNet on SDXL and Hunyuan-DiT, and CoRe$^2$ on SDXL and SD3.5-Large (its SD3.5 refine model in bf16, as the authors' sampling script runs it). Like Attend-and-Excite, InitNO and Noise Diffusion, these methods make their own images in their own pipeline, so they cannot be applied to the images of our pools. We therefore run each method's pipeline twice from the same initial latent, once with the method and once without it, for three of the ten seeds (the third to fifth of the released pool). Each kept image then costs one optimised generation, and three seeds give every prompt as many kept images as the selectors keep. The method's gain is the mean score of its images minus the mean score of these plain images, and its row in the tables is our \textsc{Random} plus that gain. Both images come from the method's pipeline, so the method-versus-plain comparison is paired within it; adding that gain to our \textsc{Random} is a reporting convention which assumes the gain carries over to our pools (sampler, guidance, precision, prompt length), not a score of images in them. The times of NPNet and CoRe$^2$ come from a separate run on one A100: 20 DrawBench prompts generated with and without the method, each timed on its own, and the time is the ratio of the two.

Noise Diffusion has no row on SD3.5-Large in \cref*{tab:abss_main}. It is a different kind of method, optimising the initial noise against a VQAScore objective rather than choosing among seeds, at a cost far beyond the screening budget this paper studies: ABSS's own Table~1 \cite{zhang2026abss} lists it at 550 NFE on SD2.1 and SD3.5-Large against 73 and 71 for ABSS. The authors had already cut its search from 50 optimisation epochs and 50 noise candidates to 10 of each, and on SD2.1, where we ran it, it costs $12.44\times$ a plain image against $1.59\times$ for ABSS and $1.85\times$ for \method-Max (\cref{tab:abss_unets}). Its authors demonstrate their SD3 pipeline only on SD3.5-Medium, and at SD3.5-Large's $1024^2$ (eleven 50-step denoising passes per image, with eleven decodes and VQAScore evaluations with gradients) we estimate the three prompt sets at about 150 A100-hours.

\begin{table}[t]
\centering
\caption{\textbf{\method and ABSS} \cite{zhang2026abss}, the closest method; both screen a pool of seeds early and finish the survivors.}
\label{tab:abss}
\scriptsize
\setlength{\tabcolsep}{3pt}
\begin{tabular}{@{}p{0.27\columnwidth}p{0.34\columnwidth}p{0.33\columnwidth}@{}}
\toprule
 & ABSS & \method \\
\midrule
statistic & cross-attention \emph{mass} on core tokens & \emph{entropy} of self-/joint attention \\
needs from the prompt & core tokens (GPT-5.1) & nothing \\
where it reads & CA layers at $16^2$ (SD1.x) or $24^2$ (SD2.x); one chosen block (DiT) & every SA/JA block; subset chosen on a pool \\
exit & step 10 of 50 (20\%), keep 3 & step 5 (Fast) or 3--12 (Max) of 50 here; step 3 of 30 on our pools; one or two exits \\
calibration & none (fixed rule) & once per model (Max) or prompt set (Fast), on a pool of seeds \\
\bottomrule
\end{tabular}
\end{table}

\newpage
\paragraph{Our implementation of ABSS.}
ABSS's paper evaluates eight backbones (SD1.4, SD1.5, SD2.0, SD2.1, SD3.0-Medium, SD3.5-Large, FLUX.1-dev and Hunyuan-DiT), not SDXL, though its released code covers two, FLUX.1-dev and Hunyuan-DiT \footnote{https://github.com/Cool-Rayyyy1/ABSS}. So that ABSS ranks the same candidate images as every other selector, \cref*{tab:abss_main} and \cref{tab:abss_unets} use our implementation of the paper's statistic on all six backbones; the authors' code is compared at the end of this paragraph. 

\emph{Paper-exact}, under ABSS's protocol, with the statistic's settings the authors confirmed directly (Euler; the beginning and final tokens removed before the temperature softmax; the spatial mean; precision and resolution under generation settings): cross-attention at step 10 of 50, all layers and heads at $16\times16$ ($24\times24$ on SD2.1) averaged into one map; at every position a softmax over the remaining tokens of $100\cdot A$; each core token's map smoothed by a $3\times3$ Gaussian ($\sigma\!=\!0.5$) and averaged over positions, then over the core tokens; on the DiTs the attention mass on the core tokens at block 12 on FLUX.1-dev and Hunyuan-DiT and block 18 on SD3.5-Large (the authors' blocks); core tokens from GPT-5.1 with the paper's instruction and examples. On SDXL, which ABSS never ran, we implement the statistic exactly as its paper describes for U-Nets, at the coarsest cross-attention resolution SDXL has ($32\times32$, the counterpart of $16\times16$ on SD1.x and $24\times24$ on SD2.1), with the same GPT-5.1 core tokens, step 10 of 50 and keep three; nothing else is changed. 

\emph{The authors' code.} We ran the first release on FLUX.1-dev with its shipped settings ($512^2$, guidance 7.5, 50 steps, statistic at step 10, pool of ten, top three) on Attend-and-Excite prompts 101--276. ABSS picks gain +0.0019 [+0.0001, +0.0037] and +0.0024 [+0.0008, +0.0040] HPSv2.1 over its random arm for two base seeds, against +0.0044 published; the updated release, which adds Hunyuan-DiT and scores a DiT by the plain mean attention on the core tokens, run as shipped on FLUX.1-dev, gains \ResAbssCodeUpdated HPSv2.1 on the same prompts. On the same ten seeds regenerated by our harness with readings logged, the mean of the top three gains +0.0018 [+0.0006, +0.0029] with the authors' ABSS scores, +0.0040 [+0.0027, +0.0052] with the single map and, to four decimals, the same with the subset of five and +0.0054 [+0.0042, +0.0066] with the ridge (readings chosen on half of the prompts, scored on the other half). 

\emph{Against the published table.} ABSS's tables and ours share five backbones (SD1.4, SD2.1, SD3.5-Large, Hunyuan-DiT and FLUX.1-dev) and the three prompt sets, and both report HPSv2.1, so on these 15 cells ABSS's gain over \textsc{Random} can be compared, each within its own table; the images are not the same (the two \textsc{Random} rows differ by up to 0.0145 HPSv2.1), CLIP is a different model in the two tables and ABSS's paper has no SDXL, so we compare nothing else. Our paper-exact row gains less than the published one in all 15 cells: 79--98\% of the published gain on SD1.4, 41--74\% on SD2.1 and 34--74\% on SD3.5-Large; on Hunyuan-DiT 62\% on DrawBench, 24\% on InitNO and a loss on Pick-a-Pic ($-0.0018$ against $+0.0028$ published); on FLUX.1-dev no gain on DrawBench ($-0.0002$ against $+0.0025$), 62\% on InitNO and 15\% on Pick-a-Pic. On SD1.4 the published gain lies inside our 95\% interval in every cell; on the other four backbones it lies above the interval in ten of twelve cells, so there the shortfall is larger than our intervals allow for (the published table gives none). To rule out a misreading of the paper we contacted ABSS's first author and implemented the statistic as described to us (the confirmed settings above), and the gap remained; we have not found its cause and weren't able to re-establish contact. The authors' own code, run as shipped on FLUX.1-dev (at $512^2$, not the table's $1024^2$), also falls short, recovering 43\%, 55\% and 84\% of the published InitNO gain in the three runs above. The counts of \cref*{sec:select} are therefore against ABSS as we could reproduce it on identical images, not against its published numbers. Set against those instead, a comparison across different images that is indicative only, \method-Max's gain over our \textsc{Random} exceeds ABSS's published gain over its own in 11 of 15 HPSv2.1 cells (the metric \method-Max is calibrated on), 9 of 15 ImageReward cells and 9 of 15 PickScore cells, and falls short in six of the nine SD2.1 cells, where the published gains are largest.

\paragraph{Probe-Select.}
Probe-Select \cite{guo2026probeselect} trains a 6.1M-parameter network on intermediate activations; we did not retrain it, and ran the authors' released SD3.5-Large probe (trained to predict ImageReward) on the SD3.5-Large pools of \cref*{tab:abss_main}: its within-prompt Spearman with ImageReward, its own target, is \ResProbeRhoRange on the \ResProbePools prompt sets. Their probe was trained on a 28-step schedule, so ABSS's 50-step protocol is a shift.

\subsection{SD1.4 and SD2.1 }
\label{sec:supp_unets}

\input{tab/tab_abss_unets}

\Cref{tab:abss_unets} completes \cref*{tab:abss_main} with the two oldest backbones, under exactly the same protocol. They are superseded in use by the models of \cref*{tab:abss_main} and \method gains less on them. Over the two backbones, \method-Max is above ABSS in \ResTOneUnetAbss\ of \ResTOneUnetCells\ cells (\ResTOneUnetAbssHeld\ of \ResTOneUnetHeldCells\ held out), above every method of similar NFE in \ResTOneUnetEq\ (\ResTOneUnetEqHeld\ held out) and above every method including the optimisers in \ResTOneUnetAll\ (\ResTOneUnetAllHeld). It is therefore not the clear winner on these two models, but it is near the top throughout: among the methods of \cref{tab:abss_unets} (\method-Fast aside) it is first, second or third in 21 of the 24 cells (15 of the 18 held out), and in 18 of the 19 cells it does not lead, what is ahead of it includes a latent optimiser, which costs $3.22\times$ (Attend-and-Excite), $11.22\times$ (InitNO) or $12.44\times$ (Noise Diffusion) the time of a plain image against $1.62\times$ and $1.85\times$ for \method-Max. ABSS is ahead of it in four cells (three on CLIP), as is \textsc{Golden}. Of the \ResTOneUnetLostHeld\ held-out cells it loses, \ResTOneUnetLostToOptimisers\ go to InitNO, Attend-and-Excite or Noise Diffusion, which optimise the latent at 75--550 NFE rather than choosing among the ten seeds. Their margins are mostly beyond what an HPSv2.1-calibrated selector can reach: a perfect HPSv2.1 picker, the best three of the ten seeds by HPSv2.1, still loses six of those cells, and on the InitNO prompts of SD1.4 InitNO's ImageReward (1.36, our \textsc{Random} plus its gain in its own pipeline, so not scored on the same images) is above even the best three of the ten pool images by ImageReward itself (1.25).
The comparable-NFE count of \cref*{sec:select} takes an NFE within 10\% as comparable, so it includes Attend-and-Excite on SD1.4 (75 NFE against \method-Max's 78).
Other calibrations (one ridge for both U-Nets, the other aggregation order, SDXL's ridge, or ImageReward itself as the target for the ImageReward column) were within noise of \cref{tab:abss_unets} or worse. The two methods are complementary rather than rivals: a pipeline can let \method choose the seeds and then optimise them.

\subsection{Head to head, and the two statistics side by side }
\label{sec:supp_h2h}

Broken down by method, \cref*{tab:abss_main,tab:abss_unets} give: against each method of similar NFE in each cell, \method-Max is higher in \ResHtHEqHeld\ of \ResHtHEqHeldN\ held-out method--cell comparisons (\ResHtHEq\ of \ResHtHEqN\ counting the fitted HPSv2.1 column), and against each method at any cost, over all four metrics: \ResHtHList. The exceptions are the latent optimisers on SD1.4 and SD2.1 (\cref{sec:supp_unets}). Significance against ABSS, as the main paper reports it, is per cell: a 95\% bootstrap interval over prompts (2,000 resamples, paired by prompt) on the difference between the two methods' kept three. The intervals are not adjusted for multiplicity, and the cells share prompts, images and correlated metrics, so the counts describe the tables rather than add up to independent confirmations. To compare the two scoring rules at the same exit we also read both statistics (ABSS paper-exact, with its GPT-5.1 core tokens) on the same pools at the same exit, step 10 of 50, keeping three of the same ten seeds: \method-Max's pick is above ABSS's on the held-out metrics in \ResEFourHeld\ of \ResEFourHeldN\ pool $\times$ metric cells (\method-Fast's in \ResEFourFastHeld) and in \ResEFourHPS\ of \ResEFourHPSN\ pools on the fitted HPSv2.1, with CLIP again the metric on which the two are closest (\ResEFourClip\ of \ResEFourClipN). How the two statistics relate was measured on twelve earlier pools under the same protocol (SD1.4, SD1.5, SD2.1 and FLUX.1-dev at $512^2$, three prompt sets each), with ABSS at step 10 and the five maps chosen per pool from readings up to step 20. Within a pool the rank correlation of ABSS's statistic with \method-Fast's score is \ResAbssRhoRange, they agree on the top seed on \ResAbssTopRange\ of prompts against a chance \ResAbssChance, and a selector that averages both z-scores closes \ResAbssCombRange\ of the gap (five maps alone \ResAbssFiveRange, ABSS alone \ResAbssOnlyRange), above both alone on \ResAbssCombAbove\ of the \ResAbssPools\ pools: the two statistics rank seeds almost independently, and combining them helps on some pools only.

\section{Selection on our own pools: compute, schedules and other models }
\label{sec:supp_pools}

\input{tab/tab_select}

\begin{figure*}[t]
\centering
\includegraphics[width=\textwidth]{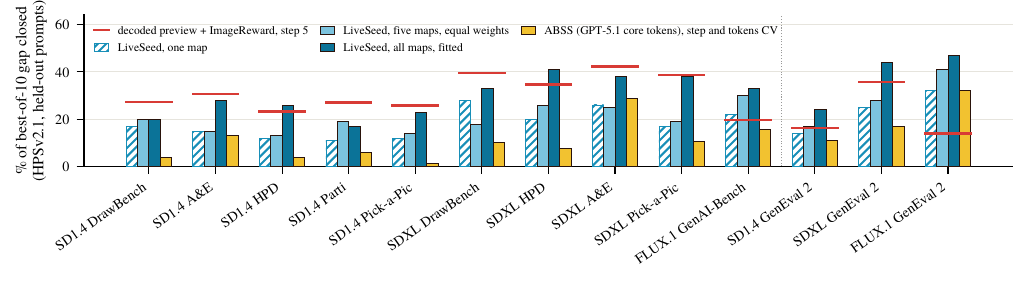}
\caption{\textbf{The ten-seed runs.} Fraction of the HPSv2.1 best-of-10 gap closed by the held-out top-1 pick, per model and prompt set (GenEval~2 pools right of the dotted line). The reading gains on every run; ABSS (GPT-5.1 core tokens), cross-validated over step and token set, is below the single map on \ResRunsAbssBelow of the \ResRunsAbssN runs where it was run; decoded-preview scoring (red line) is stronger on the U-Nets and weaker on the transformers. }
\label{fig:runs}
\end{figure*}

\begin{figure*}[t]
\centering
\includegraphics[width=\textwidth]{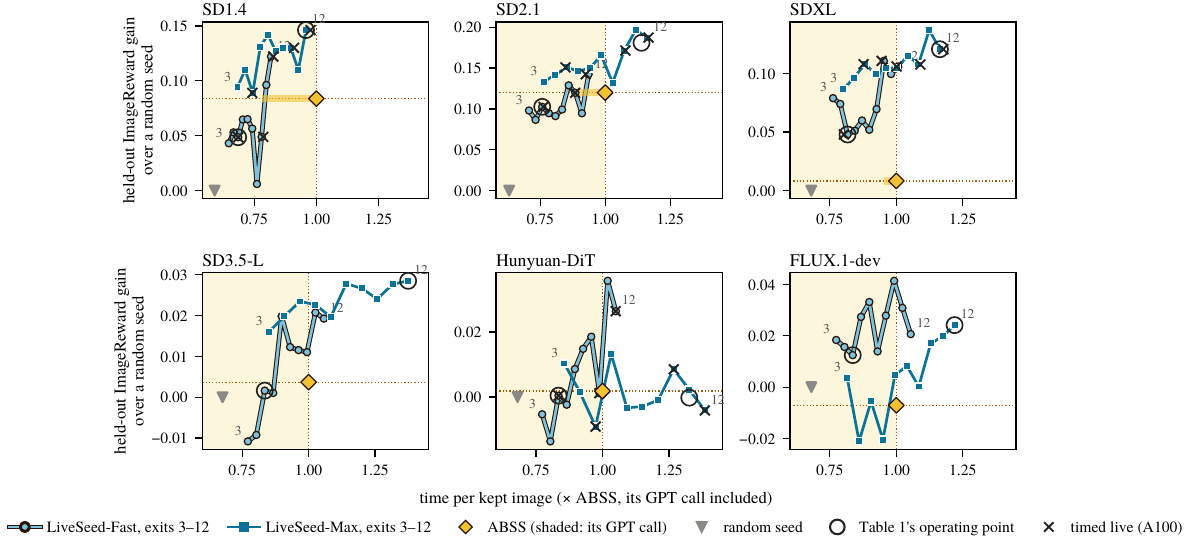}
\vspace{-6pt}
\caption{\textbf{Cost against quality under ABSS's protocol} (ten seeds, keep three) on the six backbones of \cref*{tab:abss_main} and \cref{tab:abss_unets}. Time per kept image on one A100, relative to ABSS with its GPT-5.1 call included, against the held-out ImageReward gain over a random seed, for every exit from step 3 to 12 of both forms with the fused hook (the end points are labelled). The tinted area is faster than ABSS, the thick gold bar is the part of ABSS's time taken by its GPT call, the rings are the operating points of the two tables, and crosses are live runs on the same card. The other times are derived from ABSS's measured run on each card, the measured per-step costs and \method's measured hook; SD3.5-L's per-step costs come from its 28-step runs, and SD2.1's and Hunyuan-DiT's from their own 50-step runs, whose live runs sit within 1.2\% of the derived times. On SD2.1, both forms at step 5 are faster than ABSS ($0.76\times$ and $0.85\times$ its time), \method-Max with a higher ImageReward gain than ABSS and \method-Fast with a lower one. }
\label{fig:cost}\label{fig:cost_all}
\end{figure*}

\begin{figure}[t]
\centering
\includegraphics[width=\columnwidth]{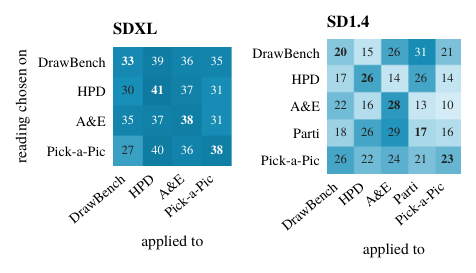}
\vspace{-14pt}
\caption{\textbf{Frozen transfer across prompt sets.} The ridge is chosen on \emph{all} prompts of the row's set and applied unchanged to the column's; cell: fraction of the target set's oracle gap closed (diagonal: within-set held-out). Every off-diagonal cell gains with an interval clear of zero; so does the frozen subset of five on all 32 pairs, and the single map on 27. }
\label{fig:transfer}
\end{figure}

\paragraph{Settings.}
Thirty Euler steps, classifier-free guidance 7.5 on SD1.x and 7.0 on SDXL (and on SD3.5-Medium for the rated images), fp16, $N\!=\!10$ seeds per prompt drawn as a deterministic function of the prompt text; previews decoded at steps 2 and 5 through an fp32 copy of the VAE (fp16 overflows on SDXL). Two orders of the reading are used on the U-Nets. Under ABSS's protocol (\cref*{tab:abss_main}, \cref{tab:abss_unets}, the same-exit comparison of \cref{sec:supp_h2h} and both axes of \cref{fig:cost}) they read the per-row entropy of \cref*{eq:entropy}, as every DiT does throughout. On our own pools and on the human ratings (\cref{tab:select,fig:runs,fig:transfer}, the SDXL results of \cref*{fig:people,fig:prediction}, \cref{tab:human_study,fig:ratingsneeded,tab:supp_pred}, and \cref{fig:humanrank}) they read the entropy of the pooled row: the attention distributions are averaged over heads, queries and the two guidance branches, and one entropy is taken, $H\big(\frac{1}{n}\sum_{i}p_i\big)$ over the $n$ rows $p_i$, where \cref*{eq:entropy} takes $\frac{1}{n}\sum_i H(p_i)$. The pooled entropy exceeds the mean of the row entropies by the generalised Jensen--Shannon divergence of the rows, so it also grows when different queries attend to different keys; the two are different features, and \cref{tab:ablation_sel} compares them as such. The ten-seed U-Net pools, the rated SDXL images and the expert-ranked benchmark were logged with the pooled row only; the fifty-seed pools log both orders, and on them the pooled row selects better at the step-3 exit and the per-row order at step 12 (\cref{tab:ablation_sel}). The one result under ABSS's protocol that reads the pooled row is the correlation between the two statistics on the twelve earlier pools (\cref{sec:supp_h2h}). Every selection and prediction number is computed from readings logged while the pools were generated; the fused hook of \cref*{sec:reading} is used in the timed runs, with one extra attention call for the per-row entropy and two for the pooled row, and each timing uses the order of the selection result it accompanies. FLUX.1-dev: 28 steps, $1024^2$, bf16, embedded guidance 3.5, hooks on all 19 double-stream and 38 single-stream blocks (image queries over the joint key set). Prompts: DrawBench 200, Attend-and-Excite 276, HPD~v2 250 (photo), PartiPrompts~\cite{yu2022parti} 240 (stratified), Pick-a-Pic 500 (test), GenAI-Bench 400 (300 advanced, 100 basic), GenEval~2 800. VQAScore: \texttt{t2v\_metrics} 1.2 with \texttt{clip-flant5-xxl}.

\paragraph{The chosen readings.}
Candidates: every logged self- or joint-attention block at the steps up to a route's last exit (steps 1--3 for an exit at step 3, 1--12 for step 12). On SDXL the DrawBench, HPD~v2, Attend-and-Excite and Pick-a-Pic pools logged 62 of the 70 self-attention blocks (the sixty at $32\times32$ and two of the ten at $64\times64$; 744 candidates over twelve steps), and the GenEval~2 pool and the rated images all 70 (840). No subset is fixed in advance in \cref{tab:select}: each calibration fold chooses its own \method-Fast subset greedily among the readings available by the route's last exit and stops when no reading improves the calibration gain, so a subset can hold fewer than five readings. The subsets that follow belong to the frozen-transfer experiment (\cref{fig:transfer}) alone: they were chosen once on all 200 DrawBench prompts of the ten-seed pool from steps 1--12 and applied unchanged to the other prompt sets with readings up to step 12 (a minus sign scores lower entropy higher). They are not used at any step-3 exit, which SD1.4's subset could not serve, since its earliest reading is at step 4. SDXL: \texttt{up.0\_att1\_tb6@3}, \texttt{up.0\_att0\_tb6@1}, \texttt{up.0\_att1\_tb6@2}, $-$\texttt{mid.att0\_tb2@3}, \texttt{down.1\_att0\_tb0@7}. SD1.4: \texttt{down.1\_att1\_tb0@4}, \texttt{up.2\_att0\_tb0@10}, \texttt{down.2\_att1\_tb0@6}.

\paragraph{The ten-seed runs (\cref{fig:runs}).}
Every form gains on every one of the \ResRunsN\ runs with an interval clear of zero (the single map closes \ResRunsOneRange\ of the oracle gap, \method-Fast \ResRunsFiveRange\ and \method-Max \ResRunsRidgeRange), and the ridge is the strongest form on all but two runs (SD1.4's DrawBench and PartiPrompts, where the five maps edge it). The share of the gap grows with the model: the ridge closes 17--28\% of it on SD1.4, a third or more on SDXL and FLUX.1-dev, and almost half on their GenEval~2 pools, the same ordering as \cref*{tab:abss_main}, where \method is strongest on SDXL and the DiTs. ABSS is below the ridge on all three GenEval~2 pools. The gains are broad rather than carried by a few prompts: over ten random half-splits of the SD1.4 and SDXL DrawBench runs every form gains on every split, 64--75\% of prompts gain under the ridge, the median gain is close to the mean, and removing the top decile of prompts still leaves a positive mean gain on both models.

\paragraph{Held-out evaluators.}
The picks also gain on metrics the forms were not calibrated on. On FLUX.1-dev/GenAI-Bench the ridge's pick gains on PickScore (significantly) and ImageReward, and the single map's significantly on both; on the DrawBench pools the single map gains ImageReward on SD1.4 and the ridge on SDXL, both significantly. ABSS is null on ImageReward on every one of these pools.

\paragraph{Matched compute on the fifty-seed pools (\cref{tab:select}).}
Every rule picks among the same $N$ logged candidates of a prompt, so all routes are scored on the same images and each route's cost in candidate-steps follows from its schedule (wall time also depends on batching, the readout, decoding and scoring, \cref{sec:supp_cost}). Decoded previews scored by a reward model are the strongest alternative where the preview is informative: on the U-Nets at step 5 they match or beat the reading on HPSv2.1 at $\Nbar\!=\!2.5$ plus a decode and an evaluator per candidate. At the earliest exit the order reverses: at step 2 on FLUX.1-dev the preview is null under both evaluators (\ResFluxPrevIRTwo\ and \ResFluxPrevHPSTwo\ of the gap) while the reading at step 3 closes \ResEarlyFLUXThree, and at step 6 (\ResEarlyFLUXSix) it is above every preview with a held-out verifier (\ResFluxHeldoutPrevRange). On held-out ImageReward, however, finishing two images and keeping the better by PickScore ties or beats \method at the same cost on every model, and with more budget best-of-$k$ with a reward model pulls ahead. On HPSv3, also held out though of the HPS family, the comparison depends on the model: at $N\!=\!10$ \method-Max at step 3 closes 18, 28 and 31\% of the gap on SD1.4, SDXL and FLUX.1-dev, against 21, 20 and 12\% for best-of-2 by PickScore. The same holds with many more seeds. With 500 seeds for each of 40 DrawBench prompts (every fifth prompt; SD1.4 and SDXL; \method-Max fitted on the fifty-seed pools of the other 160 prompts), best-of-$k$ by PickScore at the same cost has the higher ImageReward gain under each of five pruning schedules on both models, \ResEThirteenBokAhead\ of \ResEThirteenN\ comparisons of point estimates. On the fifty-seed pools (200 prompts; SD1.4, SDXL and FLUX.1-dev) we also vary the pool and the exit: $N\in\{3,6,12,20,50\}$ seeds, averaged over 2,000 random subsets per prompt, with a single exit at step 1, 2, 3, 4, 6, 8, 10 or 12, which gives $3\times5\times8=\ResEFourteenCells$ cells. In each, \method-Max, cross-validated over two folds of prompts, is compared on ImageReward with best-of-$k$ by PickScore at exactly the same $\Nbar$. The 95\% interval of the difference favours best-of-$k$ in \ResEFourteenBokSig\ cells and \method in \ResEFourteenLsSig, these all on SDXL with $N\le12$ and $\Nbar<2$, where the equal-cost reference mixes a single random seed with best-of-2. This is the limitation of \cref*{sec:limitations}, stated with its numbers.

\paragraph{Schedules, larger pools and the cascade.}
Pools of 50 seeds on 200 DrawBench prompts per model (SD1.4, SDXL, FLUX.1-dev), every seed finished, with readings logged at every block of steps 1--12 and previews decoded at steps 2, 3, 5, 8 and 15, let every schedule be replayed offline from the logged trajectories: \method single- and two-exit schedules for $N\in\{10,20,50\}$ (the first $N$ seeds drawn); best-of-$k$ for every evaluator; PSP's halving schedule ($10\!\to\!5\!\to\!2$, $20\!\to\!10\!\to\!5$, $50\!\to\!25\!\to\!12$) with ImageReward previews at 25\% and 50\%; and the cascade. A replay applies \cref{alg:liveseed} to the logged readings of the complete pool: at each exit the readings available by that step are standardised again over the seeds still alive and the top $k_j$ are kept, and the pick is scored by its logged image. The shrinking batch is not rerun, so the cost in candidate-steps is exact and the pick is a replay: in a check on 20 DrawBench prompts per model (SD1.4, SDXL, SD3.5-M and FLUX.1-dev, both forms, single and two exits), live runs with the same weights made the same pick as the replay on 16--20 of the 20 prompts at $N\!=\!10$ and on 15--20 of 17--20 at $N\!=\!20$ and 50; the live hook leaves the model's attention output unchanged, but a shrinking batch need not reproduce the full batch bit for bit. A single-exit route keeps one seed at its step. A two-exit route keeps half of the pool at step 3 and one seed at step 8, with one scorer per calibration fold for both exits. \method-Max's ridge is fitted on the complete calibration pools with the readings up to step 8, standardised over all $N$ seeds; at step 3 it applies the weights of the readings available by then, and at step 8 all of them to readings standardised over the survivors. It is not refitted on survivors. \method-Fast's subset is chosen greedily by the gain of the pick that the whole schedule makes on the calibration prompts. Where that subset holds no reading from steps 1--3, which happens in one of the two folds on SD1.4 and on FLUX.1-dev at $N\!=\!10$, the first exit has nothing to rank by and keeps the first half of the pool in draw order, so on those prompts it is an arbitrary halving. In the cascade \method-Fast, calibrated as the single exit at step 3, keeps three of the ten seeds at step 3, and the evaluator chooses among their previews decoded at step 5 on all three models. \Cref{tab:select} carries the $N\!=\!10$ results; \method-Max's two-exit schedule with $N\!=\!20$ and $50$ closes \ResTwoExitPctTwenty and \ResTwoExitPctFifty of the larger pools' gaps at $\Nbar$ \ResTwoExitNbarTwenty and \ResTwoExitNbarFifty.

\paragraph{Qwen-Image and SD3.5-Large Turbo.}
Pools on \ResTurboPrompts DrawBench prompts, ten and twenty seeds per prompt on SD3.5-Large Turbo (4 steps, $1024^2$, no CFG, readings at every step) and ten on Qwen-Image (50 steps, true-CFG 4, $1328^2$). On the four-step model the exit is at step 1 (25\% of the trajectory), so ten seeds cost $\Nbar\!=\!3.25$: \method-Max gains \ResTurboRidge in HPSv2.1 ($\times10^{-3}$), level with best-of-3 by PickScore, \ResTurboBestThreePick, and with the step-1 preview scored by ImageReward, \ResTurboPrevIROne, and below PSP, \ResTurboPSP. On Qwen-Image \method-Max at step 3 gains \ResQwenRidgeThree, above best-of-2 by PickScore on finished images, \ResQwenBestTwoPick, and \ResQwenRidgeTwelve reading to step 12.

\section{Cost }
\label{sec:supp_cost}
\paragraph{Cost accounting.}
We count the candidate-steps of \cref*{eq:pruning_cost} as NFE, reported per kept image or as the \emph{effective number of generations} $\Nbar=\mathrm{NFE}/T$ \cite{guimaraes2026psp}; classifier-free guidance doubles every route's passes alike. Under ABSS's protocol (ten seeds, keep three, exit at step $e$ of 50) a kept image costs $(10e+3(50-e))/3$ NFE, 73 at ABSS's step 10 and 61.7 at step 5, plus the hook. Wall-clock time is measured on one GPU and includes, for ABSS, its GPT-5.1 call for the core tokens (\cref*{sec:cost}).

Two sets of timings appear in this paper. The end-to-end times (\cref*{tab:abss_main,tab:abss_unets}, the crosses of \cref{fig:cost} and the live loop below) are measured on one A100-80GB; the other points of \cref{fig:cost} are derived from them as its caption says. The component costs in this paragraph and the cold-start overheads of \cref*{fig:prediction,tab:supp_pred} were measured on one H200; they are ratios on one card, so they compare routes with each other rather than with the A100 times. Per candidate, the reading costs milliseconds. The readout of the hook that logged the pools is under a millisecond per attention call on SD1.4 and tens of milliseconds on SD3.5-M, and a step-gated chunked hook brings it to 3--4\,ms with readings within $5\times10^{-4}$ of the logged ones and no change to the memory allocated at the peak (the 0.1--0.5\,GB in \cref{tab:supp_pred} is what the allocator reserves for its chunk buffers). On the DiTs, where the ridge reads every block, the fused hook of \cref*{sec:reading} takes the exact reading from one extra attention call, since PyTorch's memory-efficient kernel returns each row's log-sum-exp beside its output (the pooled row of the U-Nets needs a second call, with queries and keys swapped, for the column sums); in the live loop on FLUX.1-dev (A100, pool of ten, exit at step 3, one seed kept and finished, $\Nbar\!=\!\ResLiveFusedNbar$) the whole loop with \method-Max takes \ResLiveFusedRidge\ times as long as one plain image with the fused hook against \ResLiveUnfusedRidge\ with the unfused one, and the five maps \ResLiveFusedFive. Over SD1.4, SDXL and FLUX.1-dev the same loop (top-1 of ten at step 3, both forms) takes \ResCostTopOneX\ the time of one plain image, against \ResCostBestOfTenX\ for finishing and scoring all ten (the main paper's figures, \cref*{sec:cost}). A preview, by contrast, costs a VAE decode (30--125\,ms) plus an evaluator forward (14--417\,ms) and the evaluator's weights resident (1.6--5.6\,GB). For a pool of ten, exiting at the first read step costs 0.7--4.4\,s against 4.6--31.6\,s for finishing every candidate and scoring it with the cheapest evaluator (SD1.4 to SD3.5-M): the saving is the unfinished steps, and the reading itself is almost free.

\section{Human studies }
\label{sec:supp_human}

\input{tab/tab_human_study}

\begin{figure}[t]
\centering
\includegraphics[width=\columnwidth]{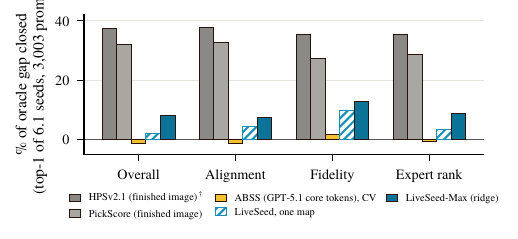}
\vspace{-14pt}
\caption{\textbf{Expert-ranked seeds} (3,003 prompts, SD1.4, regenerated with the recorded 50-step k-LMS settings): mean gain of the top-1 pick on each human target, as a share of the mean oracle gain. ABSS: the cross-attention mass on the prompt's GPT-5.1 core tokens (conditional branch, all cross-attention layers; no smoothing or temperature; beginning and end tokens not in the token set), read at one of steps 1--12 of 50, with the step and the sign cross-validated on the target as for \method's single map, on the 2,997 groups where it is defined. $^\dagger$HPSv2.1 was trained on prompts of this source. }
\label{fig:humanrank}
\end{figure}

\paragraph{Three sources of human judgement.}
The paper uses three. \emph{The crowd study} (\cref*{sec:humans}, \cref*{fig:people} and \cref{tab:human_study}): \ResHumanRaters\ Prolific participants rated all ten seeds of \ResHumanPromptsPerModel\ prompts on each of four models, \ResHumanImages\ images, so it measures what selection needs, which seed of a prompt people prefer. \emph{The expert study}: eleven annotators, all STEM PhD students fluent in English, together rated 800 images' image quality and prompt alignment over three passes. The images use a single fixed seed (123456) for each of 400 prompts (200 T2I-CompBench++, 200 TIFA) on SDXL and on SD3.5-Medium, on the same two 1--5 scales (the crowd study's rubric repeats the experts' levels). With one image per prompt, it measures whether a reading predicts the rating across prompts, and it is the target of the prediction results (\cref*{fig:prediction}, \cref{tab:supp_pred}; rubrics and agreement in \cref{sec:supp_pred}). \emph{The expert-ranked benchmark}: ImageRewardDB's expert ranks and ratings of SD1.4 images, regenerated from their recorded seeds (\cref{fig:humanrank}; construction below). Both studies' ratings and images are released with the code (\cref{sec:supp_repro}).

\paragraph{Why two studies.} The two studies trade control for scale, and each answers a question the other cannot. The experts were instructed in person on the rubric and shown and explained a selection of rated examples before they began; they then rated their randomly ordered images in their own time, and one of the authors checked their ratings by hand to confirm that the rubric had been understood. Their ratings are therefore the better-controlled measurement, but eleven people can rate only so many images. With one seed per prompt they say how good a prompt's image is, not which seed of a prompt is better, which is what selection needs. The crowd study supplies that, at a scale experts could not: all ten seeds of every prompt on four models, \ResHumanImages\ images rated by \ResHumanRaters\ people. Crowd raters saw only the written rubric at the start and beside each image, so the study relies on them reading the prompt and the rubric; it enforces this with scrambled check images and exclusion rules (below) and measures it by agreement within a prompt (\emph{Data quality}). Where the two overlap, on 80 SDXL images, their alignment ratings agree to the noise ceiling and their quality ratings do not, which is why the prediction results are scored against the experts and the selection results against the crowd.

\paragraph{The crowd study: protocol.}
\ResHumanPromptsPerModel\ prompts per model, 40 each from DrawBench (keeping its misspelled and rare-word prompts), T2I-CompBench++ and TIFA, ten seeds each (seed 123456 first, so that SDXL's first image of every T2I-CompBench++ and TIFA prompt is one the expert study rated), on SDXL and SD3.5-Large (30 steps, guidance 7.0), FLUX.1-dev (28 steps, embedded guidance 3.5) and SD3.5-Large Turbo (4 steps, no guidance): \ResHumanImages\ images at $1024^2$. Participants were adult Prolific~\cite{palan2018prolific} users on desktop computers with a 98--100\% approval rate and fluent English, paid \ResHumanPay\ for a session advertised at ten minutes (median \ResHumanMedianMinutes). A session showed 42 images one at a time, four prompts $\times$ ten seeds plus two check images, each with its prompt and the two rubrics, then four choice pages with the ten images of a prompt not rated in the first part, from which the participant picked a first, second and third choice. The checks were scrambled copies of an image of the same prompt, whose image quality had to be rated 1 or 2; one failed check, or 90\% or more identical ratings, excluded the session (paid if its data were received complete, including sessions returned or timed out on Prolific, and not paid otherwise); both failed rejected it if submitted; excluded sessions were replaced so that every prompt $\times$ model grid has three raters who passed. The analysis uses exactly these \ResHumanRaters\ retained raters: the 480 grids form 120 batches of four, each rated by three participants, and no participant rated more than one batch. In all, 408 participants took part; besides the \ResHumanRaters\ retained, 34 were excluded (one failed check, 90\% or more identical ratings, or an unfinished session), 12 failed both checks, and two passed but were surplus to the three raters of their batch. We rejected 15 submissions on Prolific: ten for failing both checks, three of the 34 excluded, for low effort (so these three were not paid), and two that sent no data; the other two participants who failed both checks returned the study or timed out without submitting. The released data hold \ResHumanRatings\ ratings and \ResHumanTopThree\ top-three choices with the rater replaced by a salted hash and all timing, session and device fields removed.

\paragraph{Data quality.}
Agreement is measured within a prompt, since the question is whether raters agree about \emph{seeds}: Krippendorff's $\alpha$~\cite{hayes2007krippendorff} with each rater's mean over the grid subtracted (the crowd calibration targets go one step further and z-score each rater's ten ratings of a prompt before the three raters are averaged) is \ResHumanAlphaAlign\ for alignment and \ResHumanAlphaQuality\ for quality, and the reliability of the three-rater mean, ICC(3,3)~\cite{shrout1979icc}, is \ResHumanICCAlign\ and \ResHumanICCQuality. Against the expert study on the 80 SDXL images both rated, alignment repeats at the noise ceiling ($r$ \ResHumanRepeatAlign, ceiling \ResHumanRepeatAlignCeiling) and quality does not (\ResHumanRepeatQuality\ against \ResHumanRepeatQualityCeiling): crowd raters judging an image among its nine siblings in about ten seconds weigh quality differently from trained raters seeing one image per prompt. Adding back the 14 raters excluded for flat responses, or dropping the 19 kept raters whose alignment ratings were at chance, moves the calibration targets by at most 0.03 in correlation. The Qwen3-VL-32B judge, asked the same rubrics, agrees with the crowd on alignment and less on quality, as it does with the experts (\cref{sec:supp_pred}).

\paragraph{Seeds $\times$ exit on the crowd ratings.}
\Cref*{fig:people} and \cref{tab:human_study} read \method-Max, calibrated on HPSv2.1, on sub-pools of $N\in\{3,6,10\}$ seeds drawn from each prompt's ten, and score its pick against a random seed, and against best-of-$k$ by PickScore at the same cost, in within-prompt $z$ units of the three-rater mean. Every map is refitted in five-fold cross-validation over the 120 rated prompts, repeated with fresh folds, so a pick is never scored on a prompt its map was fitted on; preference gives 3, 2 and 1 points to a rater's first, second and third choice; best-of-$k$ uses exactly \method's cost, mixing $\lfloor k\rfloor$ and $\lceil k\rceil$; and the pooled intervals resample each prompt jointly across the four models. The intervals resample prompts, while each rater rated four prompts and ranked four others; with a two-way cluster-robust standard error over prompts and rater sessions instead, one of the 22 intervals of \cref{tab:human_study} that exclude zero no longer does (the pooled alignment deficit against best-of-$k$ at $N\!=\!3$), and a bootstrap that resamples prompts and raters independently, which counts each rated set's variance more than once in this design, keeps 9 of the 22. The gain is clearest on SDXL, where the pick beats a random seed on every target at $N\!=\!3$ and 6 and the intervals reach zero at $N\!=\!10$. Pooled over the four models people prefer the pick and choose it first more often than a random seed, while FLUX.1-dev and Turbo alone do not clear zero. Against best-of-$k$ by PickScore at the same cost the pick is significantly worse in 11 of the 45 cells (five on Turbo, two on SD3.5-Large and four pooled, all on quality or alignment, none on preference) and significantly better in one (SDXL quality at $N\!=\!3$); the other 33 intervals include zero, which does not show that the two are equal. The comparison with best-of-$k$ on automatic evaluators is in \cref{sec:supp_pools}.

\begin{figure*}[t]
\centering
\includegraphics[width=0.78\textwidth]{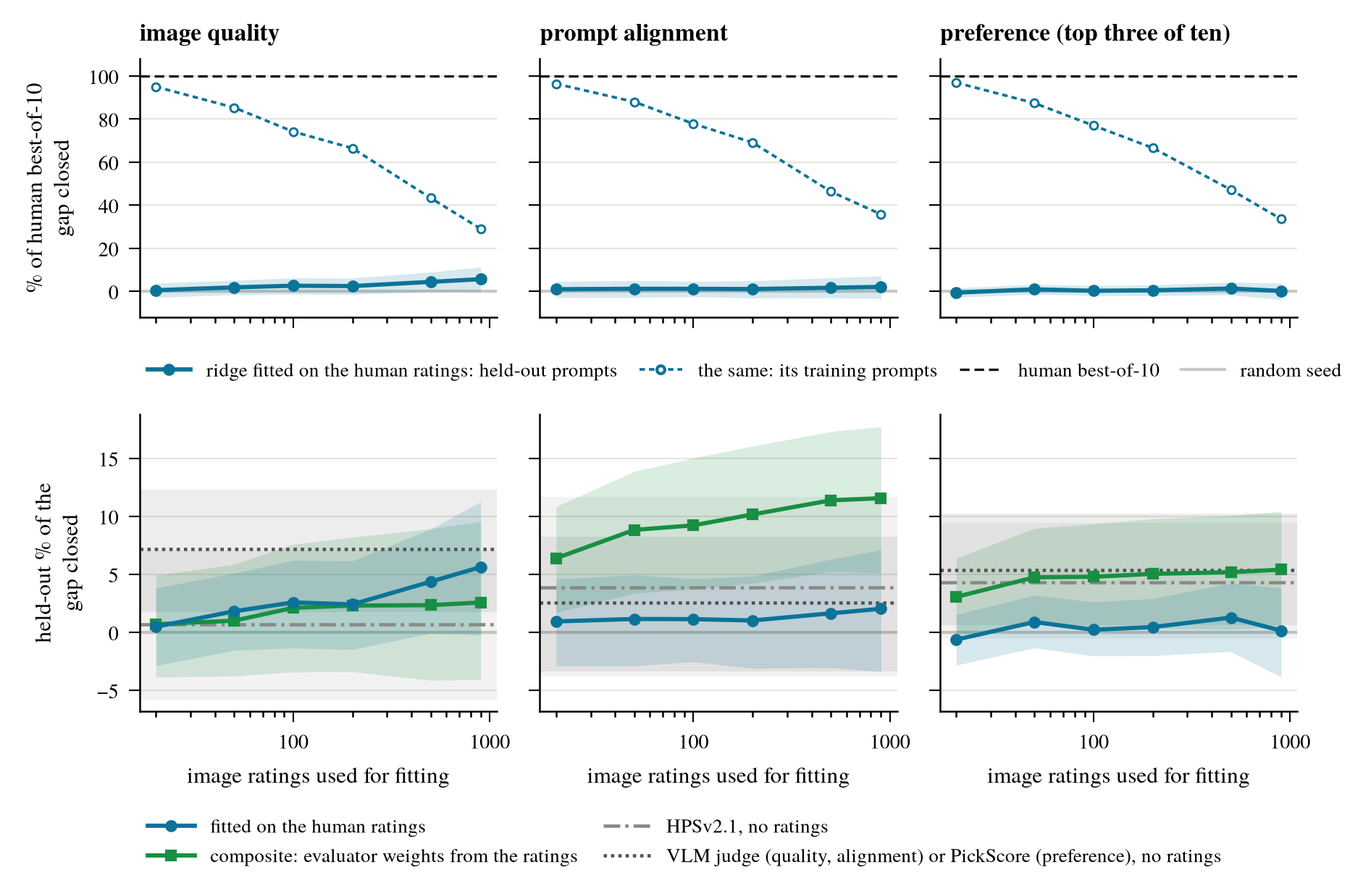}
\vspace{-8pt}
\caption{\textbf{How many ratings does calibration need?} Held-out share of the human best-of-10 gap closed by \method-Max at exit 3, fitted on $n$ crowd-study ratings pooled over SDXL, SD3.5-Large and FLUX.1-dev (Turbo excluded), against calibration on HPSv2.1 (no ratings) and on a rating-weighted composite of evaluators (a ridge on the automatic evaluators' scores, fitted on the same rated images, whose prediction is then the target on every training image); top: the same fit on its own training prompts. Shaded: 95\% intervals. }
\label{fig:ratingsneeded}
\end{figure*}

\paragraph{How many ratings calibration needs (\cref{fig:ratingsneeded}).}
We fit \method-Max directly on $n$ of the crowd ratings, pooled over SDXL, SD3.5-Large and FLUX.1-dev at exit 3, and score it on held-out prompts: at none of the six budgets up to 900 ratings, on either target, is the human fit detectably different from calibration on HPSv2.1, the intervals being about $\pm8$ points of the gap, so this is not an equivalence result; weighting the evaluators by the ratings (the composite) beats HPSv2.1 on alignment at \ResEFifteenCompositeBetter\ budgets, and with the four-step Turbo model included the human fit is better on quality.

\paragraph{Construction of the human-ranked benchmark.}
ImageRewardDB groups its images by prompt and gives each an expert rank within its group plus three 7-point ratings (overall, image-text alignment, fidelity). Its images come from DiffusionDB, whose metadata records seed, sampler, steps, guidance and resolution. Keeping groups produced under one configuration (SD1.4, k-LMS, 50 steps, $512^2$, guidance 7) leaves 4,059 groups and 24,855 images, with a within-group standard deviation of the overall rating of 0.9 on the 7-point scale. Each image is reproduced by drawing the initial latent as float32 standard normal noise from a CUDA generator seeded with the recorded seed and sampling with the LMS scheduler at the recorded settings. We regenerate all 24,855 images with hooks, score every regeneration against its original by CLIP-image cosine, and keep the 3,003 groups (18,445 images) whose images all reproduce above 0.95 (median 0.999; on a pilot of three groups a different-seed control scores 0.73). Unlike the main text, each rule here is calibrated on the expert rating it is scored on: fitted on half of the groups and scored on the other half, and the reverse (alternate groups). The targets are the four human quantities, with expert rank negated so that a positive gain is a better-ranked pick; HPSv2.1 is a target only in the check below. The ridge and the five maps gain on all four targets with intervals clear of zero and the single map on three; ABSS gains nothing on any of the four (specified in the caption of \cref{fig:humanrank}; with its step and sign cross-validated it has more freedom than the published rule, which fixes both); the reward models, which score the finished image and were trained on choices among images of this kind, gain two to five times as much. The reading's gain is not a copy of theirs. We remove from each of the four ratings its linear dependence on HPSv2.1 within groups (rating and HPSv2.1 centred within each group, one least-squares slope over all images) and rerun the pipeline on the residuals: the ridge still gains on all four, by 0.03--0.06, every interval clear of zero. The residuals are uncorrelated with HPSv2.1 within groups, which does not by itself hold the gain of HPSv2.1's own top pick at zero; measured, that pick is slightly below the group mean of the residuals, by 0.02--0.07 of a point on the three ratings and 0.07 of a rank, with the interval below zero on all but fidelity. With HPSv2.1 itself as the target the same pipeline closes 16--22\% of the gap.

\paragraph{The judge on the picks.}
On the ten-seed pools of SD1.4, SDXL and FLUX.1-dev the judge also graded the alignment of each rule's pick against the other seeds of its prompt. Neither early statistic moves this grade: the judge prefers \method-Max's pick to another seed of the same prompt about as often as chance, whether calibrated on HPSv2.1 (\ResJudgeRidgeMean) or on the judge itself (\ResJudgeRidgeJudgeMean), and so does ABSS as read on our pools (\cref{sec:supp_pools}) (\ResJudgeAbssMean). Rules that see an image do better: a decoded preview scored by ImageReward (\ResJudgePrevMean, above chance on \ResJudgePrevSig\ of \ResJudgePrevPools\ pools), HPSv2.1 on the finished image (\ResJudgePostMean) and the oracle (\ResJudgeOracleMean). The reading does not capture atom-level alignment at the steps it sees, the limitation of \cref*{sec:limitations}.

\paragraph{Prediction is not ranking.} Predicting across prompts and ranking within them come apart on one set of images: on the 200 DrawBench prompts the SD3.5-M alignment hotspot correlates with the judge's grade across prompts at $|\rho|=0.27$ for any single seed slot and gains nothing within prompts (+0.08 [$-$0.02, +0.17] of a grade), as in \cref*{sec:calib}.

\section{Prediction: full table and checks }
\label{sec:supp_pred}

\input{tab/tab_supp_pred}

\paragraph{The expert ratings.}
The prediction results use the expert study (\cref{sec:supp_human}): eleven annotators were each given a random set of the prompts, and each of the 800 images was rated in three passes by different annotators, on two 1--5 rubrics. The ratings are labelled by pass; which annotator gave which rating is not recorded. Prompt alignment: 5 every subject, attribute, count and relation present as requested; 4 one minor detail wrong; 3 the main subject present but one severe compositional error; 2 only the general theme; 1 unrelated. Image quality, graded ignoring the prompt: 5 no artefacts, correct anatomy and proper perspective; 4 very minor imperfections; 3 noticeable artefacts, object structure intact; 2 severe structural issues; 1 corrupted. Agreement is good on both rubrics and higher for alignment than for quality (Krippendorff's $\alpha$ 0.72--0.81). The two targets are only weakly related (0.19 on SDXL, 0.39 on SD3.5-M), so a predictor of one is not automatically a predictor of the other, and partialling out the other rating moves no hotspot by more than 0.02. Across prompts, a single rating agrees with the mean of the other two at 0.77--0.85 (this is a different quantity from the crowd study's agreement within a prompt, \cref{sec:supp_human}), so the mean of three ratings caps any predictor's correlation at about 0.95: \method-Max's 0.41--0.46 on quality is far from that ceiling, and so is every evaluator.

\paragraph{Difference tests.}
Paired bootstraps of the difference in $\rho$ between \method-Max (steps 1--12) and each evaluator on the same images (2,000 resamples) put the reading's lead on image quality clear of zero against every post-hoc evaluator in \cref{tab:supp_pred}, on both models. Fitting the evaluators does not close it: a ridge on all seven evaluators' scores, with the same folds and preprocessing as \method-Max, predicts image quality at 0.02 on SDXL and 0.21 on SD3.5-M, below \method-Max with paired intervals clear of zero on both models, and alignment at 0.58 and 0.50, above it. Prompt alignment is different: the reading ties ImageReward and HPSv2.1 on SDXL and is above PickScore and CLIP there, but on SD3.5-M it is below ImageReward and PickScore, and it is below VQAScore on both models. Alignment is a question about the prompt's words, and self-attention has no text keys to attend to; the text-key columns of SD3.5-M's joint maps do, and adding the mass the image queries put on the text keys (as one scalar and as the per-token vector) to the ridge lifts its alignment $\rho$ from 0.15 to 0.39.

\paragraph{Prompt-only baseline and partial correlation.}
A ridge on the CLIP ViT-L/14 text embedding of the prompt and the logarithm of its token count, under the same folds, already reaches 0.35--0.43 on all four targets (\cref{tab:supp_pred}): across prompts, much of what any predictor sees is which prompts are hard. The readings add to it for image quality, with a partial correlation of about 0.3 on both models, and a joint ridge of prompt and readings is above either alone; for alignment they add something on SDXL and nothing distinguishable from zero on SD3.5-M. Selection is immune to this confound: the prompt embedding is the same for every seed of a prompt, so it cannot rank them, and selection only compares seeds of one prompt.

\paragraph{Split dependence and the permutation null.}
Over ten random half-splits the ridge's image-quality correlation moves by about $\pm0.03$ and never falls below 0.33; the single map and the five maps vary more, as fewer readings would. A permutation test that repeats the whole search over every block and step on shuffled ratings puts the 95th percentile of the best null correlation at 0.17--0.19, below every hotspot we report ($p\le0.002$), so the hotspots are not an artefact of searching many candidates. Before the two-fold split, each reading is z-scored and each rating centred over all 400 images (\cref{tab:calib}). The z-scoring therefore uses the readings of the held-out images but none of their ratings, and the held-out ratings reach the fit through one number only, the mean rating of the 400 images that is subtracted from the target. Recomputing both statistics on the training fold alone changes the ridge's held-out $\rho$ (steps 1--12) by at most 0.005, upwards in two of the four cells and downwards in two.
\begin{table}[t]
\centering
\caption{\textbf{Ablations of the prediction} on the rated images (held-out $\rho$ with image quality). The two single-map rows are in-sample, which can only flatter them, and they still fall below the held-out ridge; --: not applicable (SD3.5-M is a transformer with one resolution and joint rather than cross-attention; SDXL has no text keys in its self-attention). Selection ablations: \cref{tab:ablation_sel}. }
\label{tab:ablation}
\scriptsize
\setlength{\tabcolsep}{2.5pt}
\begin{tabular}{lcc}
\toprule
Variant & SDXL & SD3.5-M \\
\midrule
ridge, every block, steps 1--12 (default) & 0.46 & 0.41 \\
\quad steps 1--3 only & 0.40 & 0.38 \\
\quad step 1 only (70 / 24 readings) & 0.35 & 0.39 \\
\quad step 12 only & 0.34 & 0.34 \\
\quad top-5 / top-80 readings by calibration $|\rho|$ & 0.23 / 0.30 & 0.24 / 0.35 \\
\quad $32\times32$ blocks only & 0.44 & -- \\
best single map, self/joint attention (in-sample) & 0.22 & 0.30 \\
best single map, cross-attention (in-sample) & $\le$0.17 & -- \\
\quad + text-key mass of the joint maps (ridge) & -- & 0.44 \\
\bottomrule
\end{tabular}
\end{table}
\paragraph{Frozen readings on unseen prompts, graded by the judge.}
Frozen on all 400 rated images of a model and applied unchanged to 400 new prompts of the same mix, graded by the judge, the hotspot, the five maps and the ridge keep correlations of 0.12--0.30 with every interval clear of zero, about what calibrating on the judge itself achieves on the original prompts. These new grades are the judge's, not people's, so this shows that the fitted reading holds on new prompts, not that it predicts human ratings there.

\paragraph{The judge.}
Qwen3-VL-32B-Instruct, greedy decoding, is asked each rubric separately with the rubric text verbatim and answers with one digit; the grade is the probability-weighted mean over the digits 1--5 from the first output token. It agrees with the raters well on alignment ($\rho$ 0.62--0.70) and poorly on quality (0.26--0.43), where its grades bunch at 4.4--4.8, so judge-graded quality is a lenient proxy rather than a substitute for people (on SD3.5-M its 0.43 is above the reading's \ResPredRhoQualitySDM, but it needs a 32B model and the finished image). GenEval~2 is scored with its own official judge (Qwen3-VL-8B) and code, unchanged; its score is the Soft-TIFA geometric mean (GM).

\section{What the reading sees, robustness and ablations }
\label{sec:supp_reading}

\input{tab/tab_ablation_sel}

\begin{table*}[!t]
\centering
\caption{\textbf{Calibration settings of each experiment.} \method-Max's ridge is $\hat w=(X^\top X+\alpha I)^{-1}X^\top y$, without intercept, on readings z-scored over the unit listed ($\epsilon=10^{-9}$ in the offline fits, $10^{-8}$ in the pool simulator) and a target centred within the prompt (across images for prediction); in the two crowd-study rows the target is z-scored within the prompt instead, and a crowd rating is first z-scored within each rater's ten ratings of the prompt and averaged over the three raters; $\alpha$ is chosen from the grid (powers of ten between the bounds) by an inner two-fold cross-validation of the objective on the calibration prompts, and the ridge is then refitted on all of them. \method-Fast's maps are chosen greedily with the same objective. Entropy order: per-row is \cref*{eq:entropy}; pooled is defined in \cref{sec:supp_pools}.}
\label{tab:calib}
\scriptsize
\setlength{\tabcolsep}{3pt}
\begin{tabular}{@{}>{\raggedright\arraybackslash}p{0.2\textwidth}>{\raggedright\arraybackslash}p{0.14\textwidth}>{\raggedright\arraybackslash}p{0.17\textwidth}>{\raggedright\arraybackslash}p{0.16\textwidth}>{\raggedright\arraybackslash}p{0.1\textwidth}>{\raggedright\arraybackslash}p{0.06\textwidth}>{\raggedright\arraybackslash}p{0.07\textwidth}@{}}
\toprule
Experiment & Calibration target & Folds & Readings and exit & Entropy order & z-scored over & Ridge grid \\
\midrule
\Cref*{tab:abss_main}, \cref{tab:abss_unets,fig:cost}: ABSS's protocol (six backbones, 50 steps, ten seeds, keep 3) & HPSv2.1, top-3 gain (\cref*{eq:gain}) & two, alternate prompts; Max one ridge per model over the three prompt sets, Fast per set & all blocks, steps $\le$12; Max exit 3--12 by nested CV, Fast step 5 & per-row & prompt & $1$--$10^{4}$ \\
\Cref{tab:select,fig:runs,tab:ablation_sel,fig:transfer}: our pools (30 steps, 28 on FLUX.1-dev) & HPSv2.1 gain & two, alternate prompts & all blocks, steps up to the route's last exit ($\le$12) & pooled (U-Nets), per-row (DiTs) & prompt & $1$--$10^{4}$ \\
\Cref*{fig:prediction}, \cref{tab:supp_pred,tab:ablation}: prediction (400 rated images per model) & each human rating, Spearman $\rho$ & two, alternate images & all blocks, steps $\le$3 or $\le$12 & pooled (SDXL), per-row (SD3.5-M) & all images & $10^{-1}$--$10^{3}$ \\
\Cref*{fig:people}, \cref{tab:human_study}: crowd ratings as the test (four models) & HPSv2.1, gain & five, over the 120 rated prompts, repeated five times; fitted on every other prompt of the model's pools & all blocks, steps $\le$3 (step 1 on Turbo) & pooled (SDXL), per-row (DiTs) & sub-pool of $N$ & $1$--$10^{6}$ \\
\Cref{fig:ratingsneeded}: crowd ratings as the target (up to 900 ratings) & each crowd rating, gain & 100 repeats of 30 held-out prompts & all blocks, steps $\le$3; exit 3 & pooled (SDXL), per-row (DiTs) & prompt & $1$--$10^{6}$ \\
\Cref{fig:humanrank}: expert benchmark (SD1.4, 3,003 groups) & each expert rating, gain & two, alternate groups & all blocks, steps $\le$12 & pooled & group & $10^{-1}$--$10^{3}$ \\
\bottomrule
\end{tabular}
\end{table*}

\label{sec:ablations}
\label{sec:scope}

\paragraph{What it sees.} \Cref*{fig:qualitative} shows six prompts on which the two methods disagree. Over all \ResQualPrompts\ reported prompt--backbone pairs of \cref*{tab:abss_main,tab:abss_unets} (ABSS with its GPT-5.1 core tokens) the two top-1 picks differ on \ResQualDiffer; \method-Max's is higher on both ImageReward and PickScore on \ResQualLiveSeedBoth\ of them and ABSS's on \ResQualAbssBoth. Where the reading's signal lies, by category of the expert-rated prompts and on GenEval~2, is in \cref{sec:supp_scope}: the evidence is consistent with sensitivity to the coarse structure of the emerging image rather than to whether a particular atom of the prompt is present, though a scalar entropy cannot show which structure it is.

\paragraph{Ablations, transfer and diversity.} Whether the entropy is taken before or after pooling the attention (\cref*{eq:entropy}) matters most of the design choices, and which order is better depends on the exit (\cref{tab:ablation_sel}): on the three ablated models (SD1.4, SDXL and FLUX.1-dev) the default wins at the early exit (the pooled row on the two U-Nets, the per-row entropy on FLUX.1-dev) and the other order at step 12. Pooling the guidance branches or z-scoring with calibration-pool statistics instead of the batch's lowers the gap closed by at most 7 points. A form chosen on one prompt set works on another without re-tuning: on 32 ordered pairs of prompt sets the ridge chosen on all prompts of the source and applied frozen to the target gains on every target with intervals clear of zero (\cref{fig:transfer}), and the only quantity recomputed on the target is the within-pool z-score. Selection does not measurably narrow the output distribution on these pools (\cref{sec:supp_robust}).

\subsection{Scope: GenEval~2, prompt categories and the sign of a reading}
\label{sec:supp_scope}

\begin{figure}[t]
\centering
\includegraphics[width=\columnwidth]{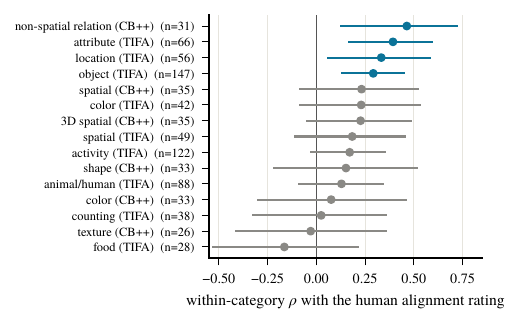}
\vspace{-14pt}
\caption{\textbf{Where the signal is.} Within-category correlation of one SDXL map (step 2, the alignment hotspot) with the human alignment rating across prompts, 95\% intervals, not adjusted for the number of categories; exploratory. The interval is clear of zero for relations, attributes and locations and not for counting, food and texture. }
\label{fig:categories}
\end{figure}

\paragraph{GenEval~2.}
Soft-TIFA GM ($\times100$) of the chosen seed, top-1 of ten on all 800 prompts. The seed matters a great deal here (random to oracle: 4.5 to 16.9 on SD1.4, 8.4 to 28.3 on SDXL, 22.9 to 50.1 on FLUX.1-dev), but the early reading captures little of it. The single map calibrated on HPSv2.1 gains about two points on SDXL and 1.5 on FLUX.1-dev (both significant) and nothing on SD1.4; calibrating on Soft-TIFA itself does no better, and ABSS is null. Scoring the finished image does far better (HPSv2.1 three to five points, VQAScore five to ten), with a decoded preview scored by ImageReward in between. Per skill on FLUX.1-dev the reading's small gains are spread evenly, while the oracle's concentrate on counting and position: the reading does not capture atom-level adherence at the steps it sees, which is why we leave it to an evaluator (the cascade of \cref{sec:supp_pools}).

\paragraph{Within-category correlations.}
\Cref{fig:categories} is the SDXL alignment hotspot (step 2) on the regenerated rated images, per category of their prompts. Partial Spearman after conditioning on the dataset and category indicators moves the headline hotspots by at most 0.07.

\paragraph{The sign of a reading.}
The sign of a map's correlation differs by modality on SDXL (CA negative, SA positive) and by target on SD3.5-M (joint attention negative for alignment at block 3 step 1, positive for quality at block 16 step 12), consistent with early joint-attention rows behaving like cross-attention and later ones like self-attention. This is why readings enter the score with a sign (\method-Fast) or a weight (\method-Max).

\subsection{Robustness and ablations}
\label{sec:supp_robust}

\paragraph{Diversity.}
DINOv2~\cite{oquab2024dinov2} Vendi score of each rule's 200 DrawBench picks (the $N\!=\!10$ sub-pools of the fifty-seed pools) and the fraction of a random seed's images within the 3-NN radius of the picks: every \method form is within \ResVendiMax of the random picks' Vendi score on SD1.4, SDXL and FLUX.1-dev, with recall at least \ResRecallMin.

\paragraph{Guidance scale.}
Thirty compositional prompts regenerated at $w\in\{3.5,5,7,9\}$: the prompt-level reading barely moves with the guidance scale (Spearman with $w\!=\!7$ at least 0.87 at every setting, absolute shifts below 0.01 on the normalised scale), and SD3.5-M's first-step reading is exactly invariant, because the conditional and unconditional trajectories have not yet diverged.

\paragraph{Replay fidelity.}
The 800 rated images regenerated with their original seed, sampler and guidance reproduce all four hotspot correlations of the rated images within 0.02. Masking the special tokens moves cross-attention entropy by at most 0.13 in $\rho$; no cross-attention statistic, with or without them, reaches the self-attention hotspots.

\paragraph{Length adjustment.}
For cross-attention the key set is the prompt and longer prompts admit higher entropy regardless of behaviour ($\rho_{E,\ln N}\in[0.41,0.78]$), so CA readings are residualised on $\ln N$ by a linear fit on a disjoint calibration set; for SA and JA the key set is fixed and the residualisation subtracts a constant, which leaves every rank correlation unchanged.

\newpage

\section{Reproducibility}
\label{sec:supp_repro}
The code repository, \url{https://github.com/alex-mcdermott/LiveSeed}, contains the crowd study's ratings, top-three choices, prompts, images (at reduced size) and rubric, anonymised as described above; the expert study's ratings and rated images; the hooks for SD1.4, SD2.1, SDXL, SD3.5, FLUX.1-dev, Hunyuan-DiT and Qwen-Image; the pool harness (generation with logged readings, and scoring); the calibration of both forms and \cref{alg:liveseed} run live; ABSS's statistic and its GPT-5.1 core-token extraction; the offline schedule simulator with bootstrap intervals; the crowd study's task, quality-control and export code; and the prompt and seed lists (its README lists every file). Every model, sampler, step count, guidance scale, seed rule, hotspot and chosen subset is stated above or in the released configuration files, and \cref{tab:calib} gives each experiment's calibration.

\input{sec/7_ethics}

%% file: tab/tab_abss_unets.tex
\begin{table*}[t]
\centering
\caption{\textbf{The same protocol on SD1.4 and SD2.1} (these models are superseded; SDXL and the DiTs: \cref*{tab:abss_main}). HPS v2.1, ImageReward (IR), PickScore and CLIP, mean of the three images kept per prompt (protocol, calibration and ABSS's implementation: \cref{sec:supp_select}). Selectors that keep three of the same ten pool images (\textsc{Random}: the pool mean; \textsc{Golden}, \textsc{ABSS} \cite{zhang2026abss}, \method) are raw means on identical images; methods with their own pipeline (\textsc{AE}, \textsc{InitNO}, \textsc{ND}) are our \textsc{Random} plus their gain over their own plain images on the same seeds. $^{\S}$ABSS's time includes one GPT-5.1 call per prompt (median 1.04\,s), 1--28\% of its time per kept image on our A100 (FLUX.1-dev to SD1.4). \method-Max's nested cross-validation chooses step 12 in 3 of its 4 exit choices. Both \method forms are calibrated on HPS v2.1, so the HPS v2.1 columns are fitted for them; IR, PickScore and CLIP are held out. Bold: every \method value above every competitor, otherwise the best competitor (\textsc{Random} is the reference, so a bold value can be below it). Time: per kept image, as a multiple of one plain 50-step image of the same backbone on the same GPU; $\dagger$ extra evaluation or latent optimisation, $*$ module training; Golden's time is one plain generation per kept image plus its validation pool (ten seeds on every validation prompt) spread over the kept test images, as ABSS's NFE convention counts it; for a new prompt it costs one plain image per kept image, and \method's offline calibration pool is likewise not in its time. }
\label{tab:abss_unets}
\setlength{\tabcolsep}{4pt}
\renewcommand{\arraystretch}{0.86}
\resizebox{\textwidth}{!}{%
\begin{tabular}{c|l|cccc|cccc|cccc|c}
\toprule
\multirow{2}{*}{\textbf{Version}} & \multirow{2}{*}{\textbf{Method}} & \multicolumn{4}{|c|}{\textit{DrawBench}} & \multicolumn{4}{c|}{\textit{InitNO}} & \multicolumn{4}{c|}{\textit{Pick-a-Pic}} & \multirow{2}{*}{\textbf{Time ($\times$)}} \\
\cmidrule{3-6}\cmidrule{7-10}\cmidrule{11-14}
& & \multicolumn{1}{|c}{HPS $\uparrow$} & IR $\uparrow$ & PickScore $\uparrow$ & CLIP $\uparrow$ & HPS $\uparrow$ & IR $\uparrow$ & PickScore $\uparrow$ & CLIP $\uparrow$ & HPS $\uparrow$ & IR $\uparrow$ & PickScore $\uparrow$ & CLIP $\uparrow$ & \\
\midrule
\multirow{7}{*}{1.4}
  & \textsc{Random} & 0.2394 & -0.1721 & 20.6693 & 0.2602 &
        0.2724 & 0.0540 & 21.8357 & 0.2791 &
        0.2468 & -0.0729 & 20.6586 & 0.2743 & 1.00 \\
  & \textsc{Golden} & 0.2466 & -0.0387 & \textbf{20.7457} & 0.2622 &
        0.2782 & 0.0681 & 21.9470 & 0.2780 &
        0.2514 & -0.0210 & 20.6812 & 0.2775 & 4.33$^{\dagger}$ \\
  & \textsc{AE} & 0.2378 & \textbf{0.0038} & 20.5600 & \textbf{0.2677} &
        0.2902 & 1.1575 & 22.1698 & 0.2964 &
        0.2422 & 0.0495 & 20.3821 & \textbf{0.2788} & 3.22$^{\dagger}$ \\
  & \textsc{InitNO} & 0.2315 & -0.0761 & 20.4414 & 0.2651 &
        \textbf{0.3017} & \textbf{1.3559} & \textbf{22.4461} & \textbf{0.2998} &
        0.2386 & \textbf{0.0833} & 20.1978 & 0.2695 & 11.22$^{\dagger}$ \\
  & \textsc{ABSS} & 0.2429 & -0.1336 & 20.7205 & 0.2598 &
        0.2793 & 0.2451 & 21.9561 & 0.2833 &
        0.2494 & -0.0511 & 20.6586 & 0.2730 & 1.69$^{\S}$ \\
  \cmidrule{2-15}
  & \textsc{LiveSeed-Fast} & 0.2444 & -0.1322 & 20.6859 & 0.2598 &
        0.2785 & 0.1907 & 21.9052 & 0.2837 &
        0.2509 & -0.1037 & 20.6764 & 0.2715 & \textbf{1.16} \\
  & \textsc{LiveSeed-Max} & \textbf{0.2468} & -0.0792 & 20.7240 & 0.2613 &
        0.2844 & 0.2777 & 21.9766 & 0.2827 &
        \textbf{0.2570} & 0.0493 & \textbf{20.7516} & 0.2787 & 1.62 \\
\midrule
\multirow{6}{*}{2.1}
  & \textsc{Random} & 0.2482 & 0.1007 & 21.0668 & 0.2614 &
        0.2835 & 0.8267 & 22.2726 & 0.2904 &
        0.2583 & 0.2115 & 20.8919 & 0.2699 & 1.00 \\
  & \textsc{Golden} & 0.2564 & 0.2673 & 21.1630 & 0.2641 &
        0.2889 & 0.9091 & 22.3498 & 0.2898 &
        0.2663 & 0.3449 & 20.9787 & 0.2707 & 4.33$^{\dagger}$ \\
  & \textsc{ND} & 0.2569 & \textbf{0.5580} & \textbf{21.2992} & \textbf{0.2867} &
        \textbf{0.2969} & \textbf{1.5169} & \textbf{22.6361} & \textbf{0.3051} &
        0.2656 & \textbf{0.4538} & \textbf{21.1306} & \textbf{0.2803} & 12.44$^{\dagger}$ \\
  & \textsc{ABSS} & 0.2520 & 0.1324 & 21.0444 & 0.2596 &
        0.2939 & 1.0334 & 22.4134 & 0.2933 &
        0.2634 & 0.3329 & 20.9779 & 0.2723 & 1.59$^{\S}$ \\
  \cmidrule{2-15}
  & \textsc{LiveSeed-Fast} & 0.2561 & 0.2424 & 21.1638 & 0.2640 &
        0.2908 & 0.9208 & 22.3390 & 0.2907 &
        0.2643 & 0.2832 & 20.8974 & 0.2691 & \textbf{1.21} \\
  & \textsc{LiveSeed-Max} & \textbf{0.2598} & 0.2787 & 21.2096 & 0.2631 &
        0.2960 & 0.9980 & 22.4496 & 0.2914 &
        \textbf{0.2684} & 0.4048 & 21.0323 & 0.2714 & 1.85 \\
\bottomrule
\end{tabular}
}
\end{table*}

%% file: tab/tab_select.tex
\begin{table*}[t]
\centering
\caption{\textbf{Seed selection at matched compute} on the fifty-seed DrawBench pools: top-1 among the first $N\!=\!10$ seeds of 200 prompts, 30 steps. Gain of the pick over a random seed in HPSv2.1 ($\times10^{-3}$) and the share of the best-of-10 gap it closes (\%: the mean over prompts of the pick's gain divided by that prompt's best-of-10 gain), in budget groups of similar effective generations $\Nbar$; Step: the preview or exit step. $^{*}$: 95\% bootstrap interval over prompts excludes zero. Bold, decided on the gain and applied to both of its columns: in each budget group, every \method value above every competing route, otherwise the best competing route. Grey$^{\dagger}$: the route scores with HPSv2.1, the table's own metric, so it is a same-metric reference rather than a competitor. $^{c}$Cascade: \method-Fast keeps 30\% of the pool at step 3 and the evaluator picks among their previews at step 5. \method rows are calibrated on HPSv2.1 and two-fold cross-validated over prompts: their picks are out of fold, but their target is the table's metric (held-out metrics: \cref{sec:supp_pools}). In the two-exit \method-Fast row, one of the two calibration folds on SD1.4 and on FLUX.1-dev chose no reading available by step 3, so on those prompts its first exit keeps the first half of the pool in draw order (\cref{sec:supp_pools}). FLUX.1-dev's 28 steps add up to 0.26 to $\Nbar$; $^{b}$on FLUX.1-dev PSP reads the previews logged at steps 5 and 8 of 28 ($\Nbar$ 3.75). ABSS is compared on the ten-seed pools (\cref{fig:runs}) and under its own protocol (\cref{tab:abss_main}). }
\label{tab:select}
\vspace{-4pt}
\scriptsize
\setlength{\tabcolsep}{3pt}
\begin{tabular}{c|l|c|c|rr|rr|rr}
\toprule
\multirow{2}{*}{\textbf{Budget}} & \multirow{2}{*}{\textbf{Route}} & \multirow{2}{*}{\textbf{Step}} & \multirow{2}{*}{$\Nbar$} & \multicolumn{2}{c|}{\textit{SD1.4}} & \multicolumn{2}{c|}{\textit{SDXL}} & \multicolumn{2}{c}{\textit{FLUX.1-dev}} \\
 & & & & gain & \% gap & gain & \% gap & gain & \% gap \\
\midrule
   & \textsc{Random} (pool mean, absolute) & -- & 1 & 244.1 &  & 268.2 &  & 298.3 &  \\
   & Oracle: best of 10 finished & -- & 10.0 & +32.4$^{*}$ & 100 & +27.4$^{*}$ & 100 & +22.4$^{*}$ & 100 \\
  \midrule
  \multirow{8}{*}{1.6--1.9} & \textcolor{gray}{Preview + HPSv2.1$^\dagger$} & \textcolor{gray}{2} & \textcolor{gray}{1.6} & \textcolor{gray}{+4.3$^{*}$} & \textcolor{gray}{16} & \textcolor{gray}{+8.8$^{*}$} & \textcolor{gray}{30} & \textcolor{gray}{+1.9} & \textcolor{gray}{8} \\
   & \textcolor{gray}{Preview + HPSv2.1$^\dagger$} & \textcolor{gray}{3} & \textcolor{gray}{1.9} & \textcolor{gray}{+6.0$^{*}$} & \textcolor{gray}{20} & \textcolor{gray}{+10.5$^{*}$} & \textcolor{gray}{34} & \textcolor{gray}{+3.2$^{*}$} & \textcolor{gray}{16} \\
   & Preview + ImageReward \cite{guimaraes2026psp} & 2 & 1.6 & +0.9 & 1 & +7.6$^{*}$ & 23 & +0.6 & 4 \\
   & Preview + ImageReward \cite{guimaraes2026psp} & 3 & 1.9 & +0.3 & 2 & +8.2$^{*}$ & 28 & +4.7$^{*}$ & 20 \\
   & Preview + PickScore & 2 & 1.6 & $-$0.3 & 1 & +6.5$^{*}$ & 22 & +1.5 & 6 \\
   & Preview + PickScore & 3 & 1.9 & +1.0 & 7 & \textbf{+9.4$^{*}$} & \textbf{33} & +4.2$^{*}$ & 13 \\
  \cmidrule{2-10}
   & \method-Fast & 3 & 1.9 & \textbf{+2.6} & \textbf{6} & +6.9$^{*}$ & 26 & \textbf{+5.2$^{*}$} & \textbf{19} \\
   & \method-Max & 3 & 1.9 & \textbf{+7.8$^{*}$} & \textbf{21} & +8.6$^{*}$ & 32 & \textbf{+6.4$^{*}$} & \textbf{27} \\
  \midrule
  \multirow{11}{*}{2.0--2.8} & \textcolor{gray}{Best-of-2, HPSv2.1$^\dagger$} & \textcolor{gray}{--} & \textcolor{gray}{2.0} & \textcolor{gray}{+12.6$^{*}$} & \textcolor{gray}{41} & \textcolor{gray}{+11.1$^{*}$} & \textcolor{gray}{41} & \textcolor{gray}{+8.9$^{*}$} & \textcolor{gray}{41} \\
   & \textcolor{gray}{Preview + HPSv2.1$^\dagger$} & \textcolor{gray}{5} & \textcolor{gray}{2.5} & \textcolor{gray}{+11.3$^{*}$} & \textcolor{gray}{32} & \textcolor{gray}{+14.6$^{*}$} & \textcolor{gray}{51} & \textcolor{gray}{+11.1$^{*}$} & \textcolor{gray}{51} \\
   & \textcolor{gray}{Cascade$^{c}$ + HPSv2.1$^\dagger$} & \textcolor{gray}{3, 5} & \textcolor{gray}{2.0} & \textcolor{gray}{+9.1$^{*}$} & \textcolor{gray}{26} & \textcolor{gray}{+11.5$^{*}$} & \textcolor{gray}{41} & \textcolor{gray}{+8.0$^{*}$} & \textcolor{gray}{35} \\
   & Best-of-2, ImageReward & -- & 2.0 & +7.9$^{*}$ & 24 & +6.8$^{*}$ & 23 & +4.3$^{*}$ & 17 \\
   & Best-of-2, PickScore & -- & 2.0 & +8.4$^{*}$ & 25 & +7.4$^{*}$ & 26 & +5.6$^{*}$ & 23 \\
   & Preview + ImageReward \cite{guimaraes2026psp} & 5 & 2.5 & +9.1$^{*}$ & 27 & \textbf{+12.4$^{*}$} & \textbf{41} & +8.3$^{*}$ & 32 \\
   & Preview + PickScore & 5 & 2.5 & \textbf{+9.7$^{*}$} & \textbf{27} & +12.0$^{*}$ & 39 & +6.3$^{*}$ & 29 \\
  \cmidrule{2-10}
   & Cascade$^{c}$ + ImageReward & 3, 5 & 2.0 & +9.0$^{*}$ & 27 & +10.7$^{*}$ & 35 & +7.0$^{*}$ & 32 \\
   & \method-Fast, two exits & 3, 8 & 2.6 & +4.0$^{*}$ & 13 & +7.7$^{*}$ & 28 & +7.0$^{*}$ & 28 \\
   & \method-Max, two exits & 3, 8 & 2.6 & +5.0$^{*}$ & 13 & +9.8$^{*}$ & 34 & +8.3$^{*}$ & 36 \\
   & \method-Max & 6 & 2.8 & +4.1$^{*}$ & 11 & +9.1$^{*}$ & 30 & \textbf{+9.2$^{*}$} & \textbf{40} \\
  \midrule
  \multirow{4}{*}{4.6--4.8} & PSP $10\!\to\!5\!\to\!2$, ImageReward \cite{guimaraes2026psp} & 25, 50\% & 4.8$^{b}$ & \textbf{+18.7$^{*}$} & \textbf{56} & \textbf{+16.4$^{*}$} & \textbf{54} & \textbf{+11.1$^{*}$} & \textbf{43} \\
  \cmidrule{2-10}
   & \method, one map & 12 & 4.6 & +5.5$^{*}$ & 17 & +8.2$^{*}$ & 28 & +6.0$^{*}$ & 24 \\
   & \method-Fast & 12 & 4.6 & +7.2$^{*}$ & 20 & +8.2$^{*}$ & 29 & +6.2$^{*}$ & 26 \\
   & \method-Max & 12 & 4.6 & +8.3$^{*}$ & 23 & +10.3$^{*}$ & 38 & +9.6$^{*}$ & 41 \\
  \bottomrule
\end{tabular}
\end{table*}

%% file: tab/tab_human_study.tex
\begin{table*}[t]
\centering
\caption{\textbf{The crowd study, in numbers.} \method-Max (calibrated on HPSv2.1, exit at step 3 of 30, of 28 on FLUX.1-dev; step 1 of 4 on Turbo) picking from $N$ seeds of each prompt, scored on the three-rater mean in within-prompt $z$ units with 95\% bootstrap intervals over prompts. Left: gain over a random seed. Right: difference from best-of-$k$ by PickScore at the same compute ($k$ finished images). Bold: the interval excludes zero. 120 prompts per model; ``pooled'' treats the four models' prompts as one set, resampled jointly. Pooled, the pick's gain over a random seed is significant on preference at every $N$, while its quality and alignment intervals include zero; against best-of-$k$ by PickScore it is lower on alignment at every $N$ and on quality at $N\!=\!10$. }
\label{tab:human_study}
\scriptsize
\setlength{\tabcolsep}{2.8pt}
\begin{tabular}{llccc|ccc}
\toprule
& & \multicolumn{3}{c|}{gain over a random seed} & \multicolumn{3}{c}{vs. best-of-$k$ by PickScore, equal cost} \\
Model & $N$ & image quality & prompt alignment & preference & image quality & prompt alignment & preference \\
\midrule
SDXL & 3 & \textbf{+0.10 [+0.05, +0.16]} & \textbf{+0.08 [+0.03, +0.14]} & \textbf{+0.09 [+0.03, +0.16]} & \textbf{+0.07 [+0.02, +0.13]} & +0.04 [$-$0.01, +0.10] & +0.06 [$-$0.00, +0.12] \\
 & 6 & \textbf{+0.14 [+0.03, +0.23]} & \textbf{+0.12 [+0.02, +0.22]} & \textbf{+0.13 [+0.02, +0.26]} & +0.05 [$-$0.05, +0.15] & +0.01 [$-$0.09, +0.11] & +0.04 [$-$0.07, +0.16] \\
 & 10 & +0.09 [$-$0.08, +0.25] & +0.13 [$-$0.01, +0.27] & +0.11 [$-$0.06, +0.30] & $-$0.07 [$-$0.23, +0.09] & $-$0.07 [$-$0.20, +0.08] & $-$0.04 [$-$0.23, +0.14] \\
\midrule
SD3.5-L & 3 & $-$0.02 [$-$0.07, +0.02] & $-$0.01 [$-$0.06, +0.04] & +0.04 [$-$0.01, +0.10] & $-$0.04 [$-$0.09, +0.01] & $-$0.03 [$-$0.08, +0.02] & +0.02 [$-$0.04, +0.07] \\
 & 6 & $-$0.07 [$-$0.16, +0.02] & $-$0.03 [$-$0.11, +0.05] & +0.09 [$-$0.01, +0.19] & \textbf{$-$0.10 [$-$0.20, $-$0.01]} & $-$0.08 [$-$0.16, +0.01] & +0.04 [$-$0.06, +0.14] \\
 & 10 & $-$0.08 [$-$0.22, +0.05] & $-$0.04 [$-$0.17, +0.09] & \textbf{+0.16 [+0.01, +0.32]} & \textbf{$-$0.15 [$-$0.29, $-$0.01]} & $-$0.12 [$-$0.25, +0.01] & +0.07 [$-$0.08, +0.23] \\
\midrule
FLUX.1-dev & 3 & +0.03 [$-$0.02, +0.08] & +0.01 [$-$0.05, +0.06] & +0.05 [$-$0.00, +0.11] & +0.03 [$-$0.02, +0.08] & $-$0.01 [$-$0.07, +0.04] & +0.03 [$-$0.02, +0.08] \\
 & 6 & +0.04 [$-$0.06, +0.13] & +0.03 [$-$0.07, +0.13] & +0.06 [$-$0.04, +0.17] & +0.02 [$-$0.07, +0.11] & $-$0.02 [$-$0.12, +0.09] & $-$0.00 [$-$0.11, +0.11] \\
 & 10 & +0.06 [$-$0.10, +0.22] & +0.07 [$-$0.08, +0.23] & +0.06 [$-$0.10, +0.22] & +0.03 [$-$0.13, +0.19] & $-$0.02 [$-$0.17, +0.15] & $-$0.05 [$-$0.21, +0.11] \\
\midrule
SD3.5-L Turbo & 3 & $-$0.02 [$-$0.07, +0.03] & $-$0.03 [$-$0.10, +0.03] & +0.04 [$-$0.02, +0.10] & \textbf{$-$0.07 [$-$0.12, $-$0.02]} & \textbf{$-$0.10 [$-$0.17, $-$0.05]} & $-$0.02 [$-$0.08, +0.05] \\
 & 6 & +0.00 [$-$0.09, +0.10] & $-$0.03 [$-$0.14, +0.07] & +0.10 [$-$0.01, +0.22] & \textbf{$-$0.11 [$-$0.21, $-$0.01]} & \textbf{$-$0.19 [$-$0.31, $-$0.08]} & $-$0.03 [$-$0.14, +0.09] \\
 & 10 & +0.01 [$-$0.15, +0.17] & $-$0.00 [$-$0.17, +0.16] & +0.14 [$-$0.02, +0.32] & $-$0.13 [$-$0.29, +0.04] & \textbf{$-$0.19 [$-$0.38, $-$0.02]} & $-$0.03 [$-$0.20, +0.15] \\
\midrule
pooled (four models) & 3 & +0.02 [$-$0.00, +0.05] & +0.01 [$-$0.01, +0.04] & \textbf{+0.06 [+0.02, +0.09]} & $-$0.00 [$-$0.03, +0.02] & \textbf{$-$0.03 [$-$0.05, $-$0.00]} & +0.02 [$-$0.01, +0.05] \\
 & 6 & +0.03 [$-$0.02, +0.07] & +0.02 [$-$0.02, +0.06] & \textbf{+0.09 [+0.04, +0.16]} & $-$0.03 [$-$0.08, +0.01] & \textbf{$-$0.07 [$-$0.11, $-$0.02]} & +0.01 [$-$0.05, +0.08] \\
 & 10 & +0.02 [$-$0.05, +0.09] & +0.04 [$-$0.03, +0.10] & \textbf{+0.12 [+0.03, +0.21]} & \textbf{$-$0.08 [$-$0.15, $-$0.01]} & \textbf{$-$0.10 [$-$0.16, $-$0.03]} & $-$0.02 [$-$0.10, +0.08] \\
\bottomrule
\end{tabular}
\end{table*}

%% file: tab/tab_supp_pred.tex
\begin{table}[t]
\centering
\caption{\textbf{Predicting the human ratings before the image exists.} Spearman $\rho$ with the mean of the three expert ratings ($N\!=\!400$ images per model; PA prompt alignment, IQ image quality). The evaluators score the finished image and the prompt-only ridge the prompt's CLIP text embedding; \method reads attention at the steps shown (held out over two folds of images). Time: what a route adds to one prompt from a cold start, as a percentage of loading the generator and generating one image (9.0\,s on SDXL, 14.2\,s on SD3.5-M), GB: the increase in peak GPU memory; one H200 with the route's models resident, median of seven runs, SDXL / SD3.5-M. Bold: every \method value above every other row, otherwise the best other row. $^\S$CAS runs as a second process. $^\P$On the 200 TIFA prompts, with the 7B question generator a new prompt needs. }
\label{tab:supp_pred}
\scriptsize
\setlength{\tabcolsep}{1.6pt}
\begin{tabular}{lcc|cc|cc}
\toprule
\multirow{2}{*}{\textbf{Route}} & \multirow{2}{*}{\textbf{Time \%}} & \multirow{2}{*}{\textbf{GB}} & \multicolumn{2}{c|}{\textit{SDXL}} & \multicolumn{2}{c}{\textit{SD3.5-M}} \\
 & & & PA & IQ & PA & IQ \\
\midrule
CLIP ViT-L/14 \cite{hessel2021clipscore} & 36 / 22 & 1.7 / 1.6 & +0.05 & $-$0.01 & +0.16 & +0.11 \\
PickScore \cite{kirstain2023pickapic} & 49 / 49 & 3.8 / 3.8 & +0.24 & +0.08 & +0.29 & +0.23 \\
HPSv2.1 \cite{wu2023hpsv2} & 80 / 40 & 5.5 / 5.6 & +0.30 & +0.05 & +0.27 & +0.09 \\
ImageReward \cite{xu2023imagereward} & 70 / 32 & 1.8 / 1.8 & +0.37 & $-$0.05 & +0.32 & +0.12 \\
TIFA$^\P$ \cite{hu2023tifa} & 133 / 80 & 13.2 / 13.2 & +0.31 & +0.10 & +0.36 & +0.04 \\
VQAScore (11B) \cite{lin2024vqascore} & 135 / 83 & 21.3 / 21.3 & \textbf{+0.63} & +0.04 & \textbf{+0.58} & +0.15 \\
CAS$^\S$ \cite{hong2024cas} & 168 / 101 & 7.9 / 7.9 & +0.05 & $-$0.09 & +0.00 & $-$0.10 \\
Prompt only (CLIP text, ridge) & 0 & 0 & +0.41 & +0.43 & +0.36 & +0.35 \\
\midrule
\method-Fast, steps 1--12 & 0.9 / 0.5 & 0.1 / 0.5 & +0.30 & +0.31 & +0.12 & +0.24 \\
\method-Max, steps 1--3 & 1.7 / 7.4 & 0.1 / 0.3 & +0.37 & +0.40 & +0.17 & \textbf{+0.38} \\
\method-Max, steps 1--12 & 6.6 / 30 & 0.1 / 0.3 & +0.36 & \textbf{+0.46} & +0.15 & \textbf{+0.41} \\
\bottomrule
\end{tabular}
\end{table}

%% file: tab/tab_ablation_sel.tex
\begin{table}[t]
\centering
\caption{\textbf{Selection ablations} (\method-Max, top-1 of 10 on the fifty-seed DrawBench pools, two-fold CV): HPSv2.1 gain ($\times10^{-3}$) and the fraction of the best-of-10 gap closed. $^{a}$The default reading is the entropy of the pooled row on the U-Nets and the mean of the row entropies (\cref{eq:entropy}) on FLUX.1-dev; the variant swaps the order. FLUX.1-dev is guidance-distilled and has no CFG branches. }
\label{tab:ablation_sel}
\scriptsize
\setlength{\tabcolsep}{2.5pt}
\resizebox{\columnwidth}{!}{\begin{tabular}{lccc}
\toprule
Variant & SD1.4 & SDXL & FLUX.1-dev \\
\midrule
ridge, every block, steps 1--12 (default) & +8.3$^{*}$ (23\%) & +10.3$^{*}$ (38\%) & +9.6$^{*}$ (41\%) \\
\quad z-score with calibration-pool statistics & +8.0$^{*}$ (23\%) & +8.4$^{*}$ (32\%) & +7.5$^{*}$ (34\%) \\
\quad the other aggregation order$^{a}$ & +11.0$^{*}$ (33\%) & +14.0$^{*}$ (48\%) & +10.0$^{*}$ (44\%) \\
\quad conditional branch only (no CFG pooling) & +8.2$^{*}$ (23\%) & +10.2$^{*}$ (37\%) & n/a \\
\midrule
ridge, exit at step 3 & +7.8$^{*}$ (21\%) & +8.6$^{*}$ (32\%) & +6.4$^{*}$ (27\%) \\
\quad the other aggregation order$^{a}$ & +1.7 (1\%) & +6.3$^{*}$ (23\%) & +5.0$^{*}$ (21\%) \\
\quad conditional branch only & +5.7$^{*}$ (18\%) & +8.6$^{*}$ (30\%) & n/a \\
\quad z-score with calibration-pool statistics & +8.3$^{*}$ (22\%) & +8.0$^{*}$ (31\%) & +4.6$^{*}$ (20\%) \\
\bottomrule
\end{tabular}}
\end{table}

%% file: sec/7_ethics.tex
\section*{Ethics Statement}
\label{sec:ethics}

The crowd study collected ratings of generated images from Prolific participants. The first page of the study described the task, the time and pay, what data would be recorded and that the anonymised ratings would be released; participants gave informed consent there before starting, and could leave at any point. No personal data beyond the Prolific identifier was collected; identifiers are replaced by salted hashes in the released data. Timestamps, response times, session and device fields have been removed. Participants were paid \ResHumanPay\ for a session advertised at ten minutes (median \ResHumanMedianMinutes\ minutes, about \pounds10.30 an hour at the median); sessions excluded by the quality checks, including sessions returned or timed out on Prolific, were paid if their data were received complete, and not otherwise, unless rejected as failed submissions (both check images failed, constant ratings or no data), in accordance with Prolific guidelines.

The study was assessed through our institution's ethics self-assessment, which determined that no ethics committee review was required: it is a minimal-risk study (anonymous ratings of synthetic images by consenting adults, with no personal or sensitive data, no deception and no vulnerable participants). Prolific's participant terms also applied. The prompts come from DrawBench, T2I-CompBench++ and TIFA and the images were generated with each model's default safety settings; participants were told the images were AI-generated. The expert study used the same two 1--5 scales with eleven annotators, STEM PhD students fluent in English, who were instructed in person on the rubric and shown examples before rating.